\documentclass{article}
\let\reportaddcontentsline\addcontentsline
\PassOptionsToPackage{sort}{natbib} \usepackage[preprint]{colm2026_conference}
\let\addcontentsline\reportaddcontentsline
\setcitestyle{numbers,square,citesep={,}}
\usepackage{placeins}

\usepackage[utf8]{inputenc}
\usepackage[T1]{fontenc}
\usepackage[english]{babel}
\usepackage{amsmath,amssymb}
\usepackage{graphicx}
\usepackage{booktabs,multirow,makecell}
\usepackage{array,longtable}
\usepackage{rotating,pdflscape}
\usepackage{subcaption}
\usepackage{enumitem}
\usepackage[titletoc]{appendix}
\usepackage{CJKutf8}
\usepackage{microtype}
\usepackage{url}
\usepackage{xcolor}
\definecolor{cvblue}{rgb}{0.15, 0.45, 0.68}
\definecolor{cred}{HTML}{A10035}
\usepackage{hyperref}
\hypersetup{colorlinks=true, citecolor=cvblue, urlcolor=cred, linkcolor=cred, anchorcolor=cred}
\usepackage{report_frontmatter}
\usepackage{setspace}
\usepackage{fdsymbol}
\usepackage{changepage}
\usepackage{wrapfig}

\usepackage{xcolor}
\usepackage{listings}
\usepackage{tcolorbox}
\tcbuselibrary{listings,skins,breakable}

\definecolor{codebg}{HTML}{F7F8FA}
\definecolor{codeborder}{HTML}{D8DEE8}
\definecolor{codetitle}{HTML}{EAF0F7}
\definecolor{codeblue}{HTML}{315A86}
\definecolor{codegreen}{HTML}{42735B}
\definecolor{codeerror}{HTML}{925252}

\lstdefinelanguage{RobotJSON}{
    morestring=[b]",
    morekeywords={true,false,null},
    sensitive=true
}

\lstdefinestyle{robotbase}{
    basicstyle=\ttfamily\footnotesize,
    keywordstyle=\color{codeblue}\bfseries,
    stringstyle=\color{codegreen},
    commentstyle=\color{black!50},
    columns=fullflexible,
    keepspaces=true,
    showstringspaces=false,
    showspaces=false,
    showtabs=false,
    breaklines=true,
    numbers=none,
    tabsize=2,
    aboveskip=0pt,
    belowskip=0pt
}

\newtcblisting{robotcode}[2][]{
    enhanced,
    breakable,
    listing only,
    listing engine=listings,
    colback=codebg,
    colframe=codeborder,
    colbacktitle=codetitle,
    coltitle=codeblue,
    fonttitle=\small\bfseries,
    title={#2},
    boxrule=0.5pt,
    arc=2mm,
    left=3mm,
    right=3mm,
    top=2mm,
    bottom=2mm,
    before skip=10pt,
    after skip=10pt,
    listing options={
        style=robotbase,
        language=RobotJSON
    },
    #1
}

\tcbset{
    robotresponse/.style={
        colbacktitle=green!7!white,
        coltitle=codegreen
    },
    roboterror/.style={
        colbacktitle=red!5!white,
        coltitle=codeerror
    },
    robottext/.style={
        listing options={
            style=robotbase,
            language={}
        }
    }
}

\makeatletter
\renewcommand{\subsubsection}{%
  \@startsection{subsubsection}{3}{\z@}%
    {-1.5ex plus -0.5ex minus -.2ex}%
    {0.5ex plus .2ex}%
    {\normalsize\bfseries\upshape\raggedright}}
\makeatother

\usepackage{colortbl,needspace,float,xurl}
\definecolor{tableGroup}{HTML}{F1F2F4}
\definecolor{tableOurs}{HTML}{F0EBF7}
\definecolor{tableAccent}{HTML}{6D5795}
\definecolor{paperInk}{HTML}{282A30}
\definecolor{paperMuted}{HTML}{D4D2D0}
\definecolor{paperTeal}{HTML}{BF4B22}
\definecolor{molinxblue}{HTML}{0073C7}

\newcommand{\modelname}{Neso}

\usepackage{CJKutf8}

\newsavebox{\reporttitleiconbox}
\newlength{\reporticonoffset}
\newlength{\reporticonboldness}
\newcommand{\reporttitleicon}{%
  \settoheight{\reporticonoffset}{U}% Match the title font's capital height.
  \sbox{\reporttitleiconbox}{\includegraphics[height=1.55\reporticonoffset,
    trim={291bp 143bp 260bp 120bp},clip]{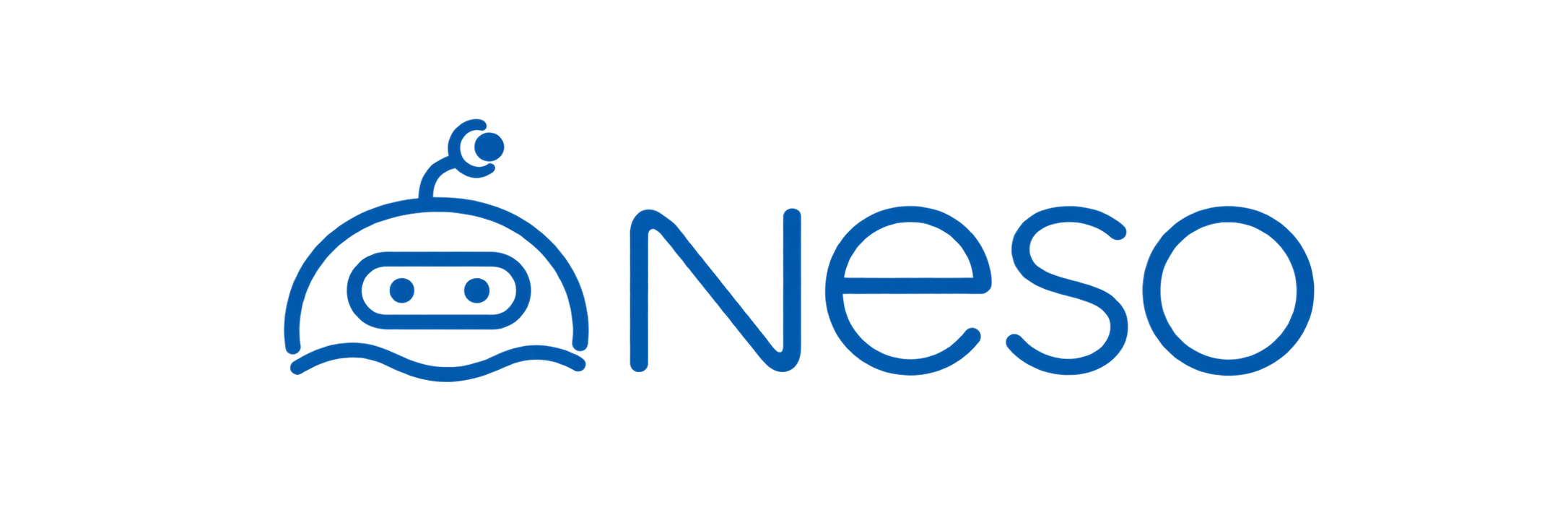}}%
  \setlength{\reporticonoffset}{0pt}% Align the cropped logo with the title baseline.
  \kern0pt%
  \raisebox{\reporticonoffset}{%
    \rlap{\kern-\reporticonboldness\usebox{\reporttitleiconbox}}%
    \rlap{\kern\reporticonboldness\usebox{\reporttitleiconbox}}%
    \rlap{\raisebox{\reporticonboldness}{\usebox{\reporttitleiconbox}}}%
    \rlap{\raisebox{-\reporticonboldness}{\usebox{\reporttitleiconbox}}}%
    \usebox{\reporttitleiconbox}}%
  \kern0.10em% Space between the wordmark and the colon.
}

\title{\texorpdfstring{\reporttitleicon\hspace{0em}}{Neso}: Unlocking Robot-Use Capability  \\ in LLMs Efficiently via Reinforcement Learning}
\author{MolinX Team}
\reportdate{\today} % Automatically use the compilation date.
\reporthomepage{https://molinx.com/research/neso/}
\reportgithub{https://github.com/molinx-ai/Neso}
\reporthuggingface{https://huggingface.co/collections/molinx-ai/neso}
\begin{document}
\onehalfspacing
%%%%%%%%%%%%%%%% FRONT MATTER %%%%%%%%%%%%%%%%
\pagenumbering{arabic}
\reporttitlepage

\begin{abstract}
We introduce \modelname{}, a family of open-weight robot-use agent (RUA) with 4B and 27B variants for closed-loop robot manipulation. Both models issue end-effector commands directly from task instructions, visual observations, and robot state. We train \modelname{}-27B through simulated interaction on LIBERO-Spatial tasks, without expert demonstrations or external action policies. To facilitate efficient reinforcement learning (RL) for \modelname{}-27B, we devise \modelname{}-RL that uses a tree-structured curriculum to accelerate exploration on full tasks, verifiable task progress to address sparse rewards, and staged context annealing to reduce the cost of long rollouts. We further distill the successful RL rollouts of \modelname{}-27B into \modelname{}-4B and refine it with RL to enable local deployment of RUA. On LIBERO-Spatial, post-training raises the success rate of \modelname{}-27B from 0.2\% to 70.6\%, and the 4B model even reaches 71.6\%. In addition, \modelname{}-27B shows strong robustness to various task perturbations, obtaining 67.8\% and 68.2\% success rates on the Spatial subsets of LIBERO-Plus and LIBERO-PRO, respectively. More surprisingly, although trained only on a single-arm Franka in simulation, it achieves 60.0\% zero-shot success rate on the \texttt{general-pickup} task of RoboDojo (dual-arm ARX-X5 in simulation) and succeeds in 12 of 40 trials on four unseen real-robot tasks (OpenARM).
This study provides an efficient approach for robot-use agent training, showing promising potential for scaling and generalizing to demanding real-world tasks.
\end{abstract}
\vspace{-1em}

\FloatBarrier
\begin{figure}[ht]
  \centering
  \includegraphics[width=\linewidth]{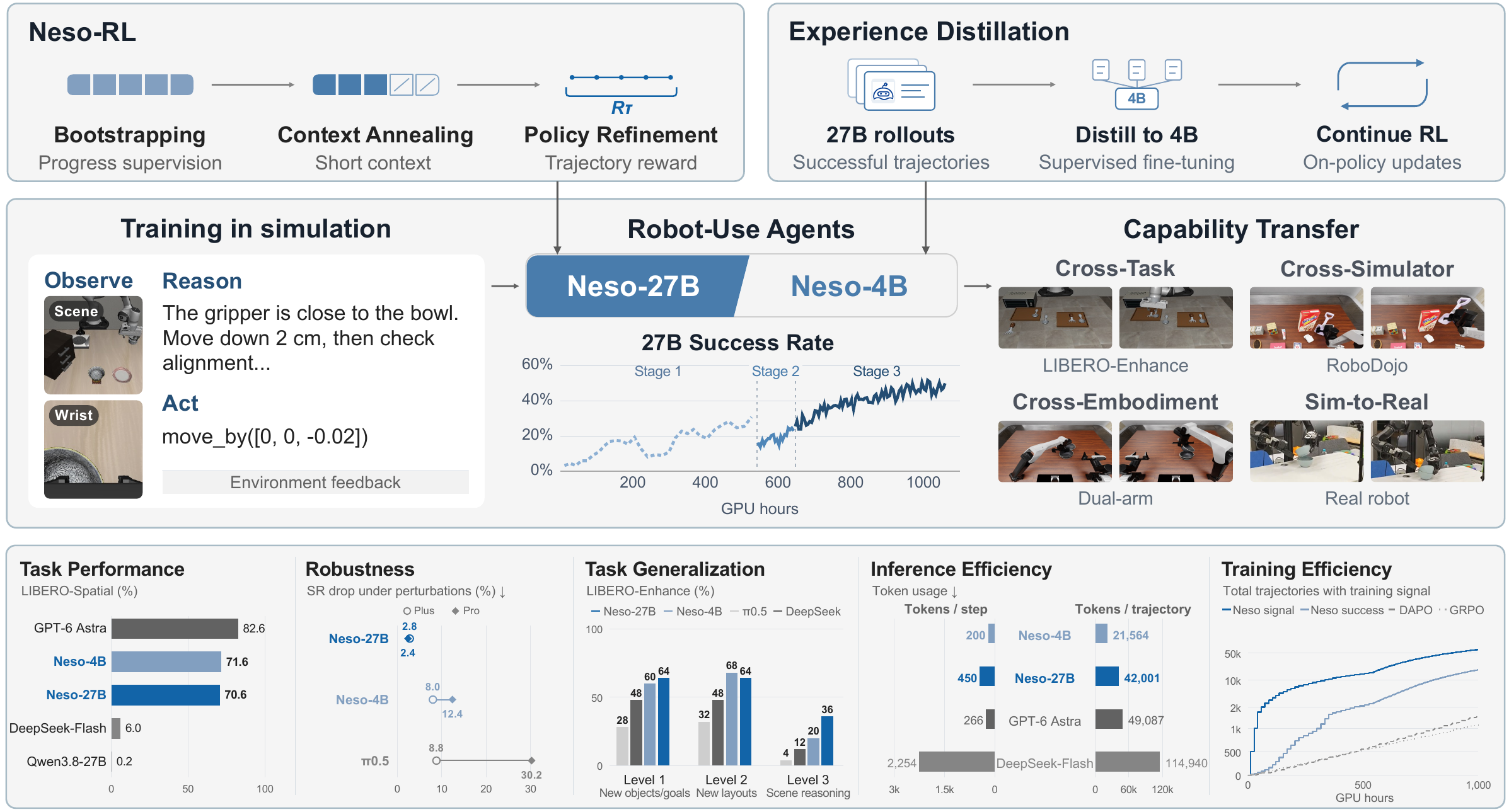}
  \caption{\textbf{Overview of \modelname{} training and capabilities.} \modelname{}-RL unlocks LLMs’ robot-use capabilities through simulated interaction, enabling \modelname{}-4B/27B to generalize across environments and transfer to real-world robots.}
  \label{fig:neso-overview}
\end{figure}

\noindent

\reportbodylayout
\raggedbottom

% Contents on a separate page between the abstract and main text.
\clearpage
\begingroup
\hypersetup{linkcolor=black}
\setlength{\parskip}{0pt}
\tableofcontents
\endgroup
\clearpage
% Uncomment when the report contains tables or figures.
% \listoftables
% \listoffigures

%%%%%%%%%%%%%%%% MAIN BODY %%%%%%%%%%%%%%%%
% Sections flow continuously after the contents.
\section{Introduction}
\label{sec:introduction}

Vision-language-action (VLA) models trained on large-scale robot demonstrations have made substantial progress in robotic manipulation~\citep{rt1,brohan2023rt2,kim2024openvla,black2024pi0,oxe}. However, they rely on costly data collection and struggle to generalize to unseen scenarios under distribution shifts~\citep{rl4vla}. To bring the knowledge and reasoning capabilities of general-purpose large language models (LLMs) into robot decision-making, recent work has explored using VLMs directly as robot policies~\citep{menon2026astra,chen2026showharness}.

\begin{figure}[t]
  \centering
  \includegraphics[width=\linewidth]{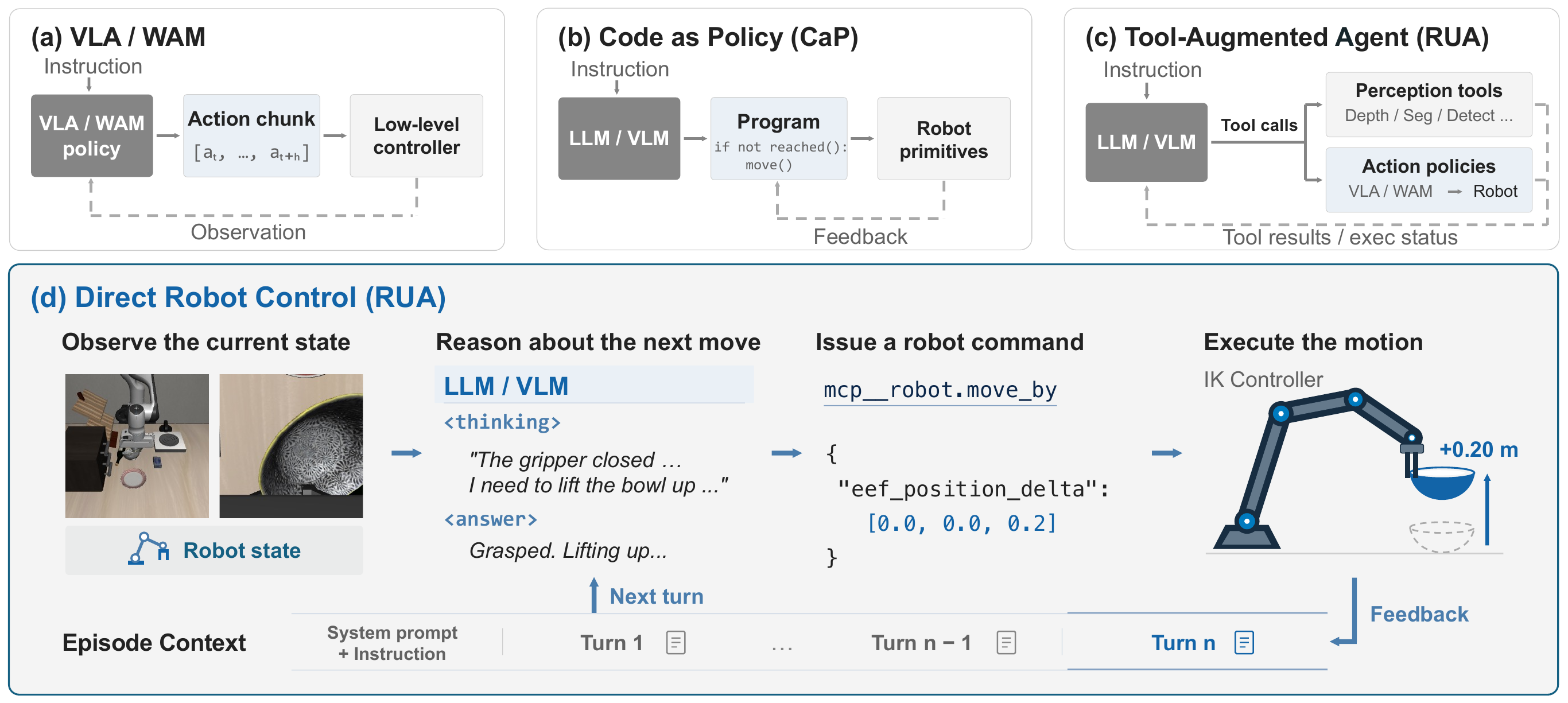}
  \caption{\textbf{Overview of robot-control paradigms.} \modelname{} enables direct robot control (d) through an observe--reason--act loop: it observes the environment and robot state, reasons over episode context, and generates robot commands, using execution feedback to guide the next turn. Its agentic design also supports integration with other robot-control paradigms.}
  \label{fig:robot-policy-comparison}
\end{figure}

In this setting, an LLM reads the task, visual observations, robot feedback, and interaction history, and directly selects the next action. Other approaches rely on learned skills~\citep{saycan}, generate programs that call perception and control modules~\citep{liang2022codeaspolicies}, use depth observations to construct 3D representations~\citep{huang2023voxposer}, or delegate action execution to external VLA policies~\citep{pyrua}. Methods in the last category retain a hierarchical architecture in which a high-level model plans and a specialized low-level policy executes actions, leaving their manipulation capabilities constrained by the underlying action policies. Figure~\ref{fig:robot-policy-comparison} provides an overview of these robot-control paradigms.

Meanwhile, large closed-source models such as GPT-6 Astra~\citep{openai2026gpt6astra} have demonstrated the potential to directly select actions and complete real-world manipulation tasks through visual feedback~\citep{menon2026astra}. However, their model weights are unavailable, restricting robot-specific post-training and self-hosted deployment. 
To bring this capability to open-weight models, reinforcement learning (RL) in simulation is a natural fit: it learns from rollouts of the model's own actions without costly teleoperation and has been shown to improve generalization. This raises a central question:

\noindent \emph{How can LLMs efficiently acquire robot-use capabilities and generalize to real-world scenes?}

\suppressfloats[t]

To act as a robot policy, a general-purpose LLM must ground instructions in the scene, reason about spatial relationships, and use feedback to guide and correct its actions. Learning these capabilities with RL poses two main challenges.
The first is \textbf{reward sparsity}. A rollout that lifts the object but fails to place it receives the same outcome reward as one that never grasps it. A reward based only on terminal success therefore provides little guidance on which failed attempts made progress.
The second is the \textbf{long-horizon rollouts}. Each turn adds new images, reasoning tokens, and robot feedback to the interaction history, causing the context to grow rapidly over long-horizon episodes. Stalled rollouts continue to consume memory and simulator time even when recovery is unlikely.

We address these challenges with \modelname{}-RL, a training strategy that equips a general-purpose LLM with robot-use capabilities. To overcome reward sparsity and bootstrap early learning, we introduce \textbf{Progress-Guided Policy Optimization}, which uses verifiable task progress as a dense reward to distinguish partial completion and assign credit to individual turns. To facilitate exploration on full tasks, \textbf{Tree-Structured Curriculum Learning} decomposes each task into a prerequisite-linked tree of subtasks and progressively unlocks parent tasks once the policy masters their children. To mitigate the cost of long-horizon rollouts, we apply a \textbf{Staged Annealing Strategy} that tightens the context budget across stages and uses early stopping to terminate stalled episodes. Together, these components enable \textbf{\modelname{}}-27B to learn generalizable manipulation policies through efficient reinforcement learning. Moreover, the successful trajectories generated during RL can be reused at no extra data cost to train a compact model (\modelname{}-4B) for on-device deployment with minimal compute.

Built on Qwen3.8-27B~\citep{qwen38}, \modelname{}-27B achieves 70.6\% success rate on LIBERO-Spatial, up from 0.2\% for the base model, with approximately 1{,}000 H100-equivalent GPU-hours of RL post-training. Its success rate remains close to this level under perturbations, reaching 67.8\% and 68.2\% on the Spatial subsets of LIBERO-Plus and LIBERO-PRO, respectively. Beyond its single-arm training environment, the policy achieves 60.0\% zero-shot success on RoboDojo General Pick-up through a dual-arm interface and succeeds in 12 of 40 trials across four tasks on a physical robot. The smaller \modelname{}-4B reaches 71.6\% on LIBERO-Spatial, matching the 27B policy on this benchmark. Together, these results show that a modest post-training budget can yield a manipulation policy that transfers across robot platforms, while the experience it generates provides a practical route to training compact embodied models.

In summary, our main contributions are threefold:
\begin{itemize}
    \item  We release \textbf{\modelname{}-27B}, a robot-use agent trained for direct robot control without expert demonstrations or agent trajectories distilled from larger models. \modelname{}-27B is robust to various task perturbations and enables \textbf{zero-shot} generalization across unseen environments, tasks, and even embodiments.
    \item We introduce \textbf{\modelname{}-RL}, an efficient RL training pipeline to address the issues of reward sparsity and compute efficiency. With \modelname{}-RL, our training reaches the same level of success rate and progress reward with only 1{,}000 H100-equivalent GPU-hours--far less than those required by standard GRPO~\cite{deepseekmath} and DAPO~\cite{dapo}.
    \item We build \textbf{\modelname{}-4B}, a competitive 4B model trained with minimal effort using only 18K RL rollouts from Neso-27B. We open-source \modelname{}-4B as well as the \modelname{}-18K dataset to advance the progress of local robot-use agent.
\end{itemize}

\section{\modelname{}-RL}
\label{sec:training_recipe}
\label{sec:framework}
\begin{figure}[!t]
    \centering
    \includegraphics[width=\linewidth]{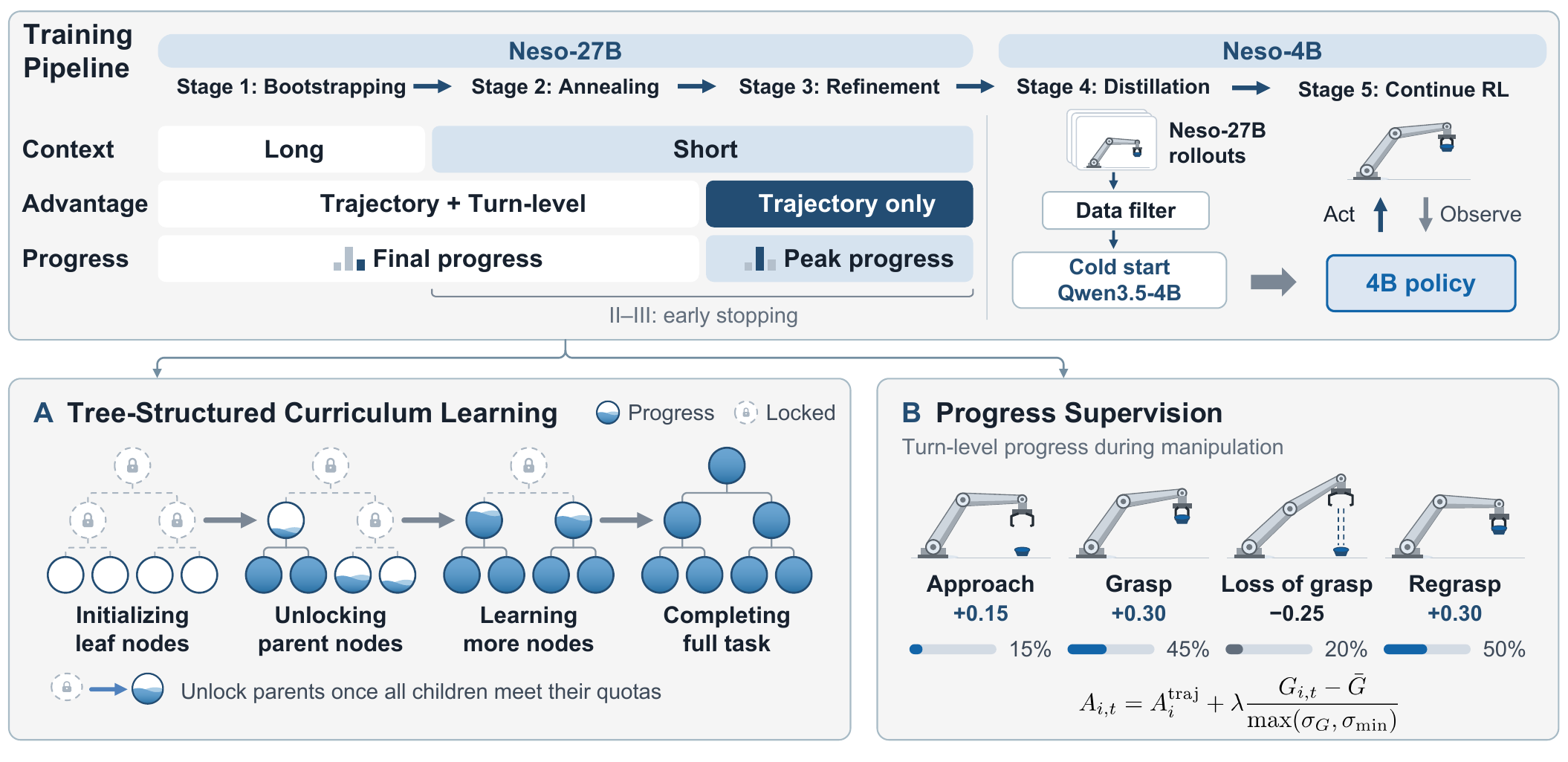}
    \caption{\textbf{Training pipeline for \modelname{}-27B and 4B.} Stages 1-3 train the 27B policy. Its filtered rollouts provide supervision for the 4B student in Stage 4, followed by reinforcement learning in Stage 5. Panel A shows how child nodes unlock their parent in the curriculum tree. Panel B illustrates turn-level progress as the robot grasps, drops, and regrasps objects.}
    \label{fig:neso-training-pipeline}
\end{figure}

We formulate robotic manipulation as a multi-turn decision process. Given a task instruction $x$ and the interaction history, an LLM policy $\pi_\theta$ reasons about its next action and issues tool calls for perception or control~\cite{react}. The resulting observations and execution feedback update the history on which the next decision is based. Figure~\ref{fig:neso-training-pipeline} illustrates how we use these interactions to train the two \modelname{} policies. We first train \modelname{}-27B in simulation through on-policy reinforcement learning, using verifiable physical progress to guide early exploration before shifting to trajectory-level refinement. We then use successful trajectories from the 27B policy to fine-tune \modelname{}-4B and continue training the smaller policy with on-policy reinforcement learning.

\subsection{Progress-Guided Policy Optimization}

Our policy optimization builds on Group Relative Policy Optimization (GRPO)~\cite{deepseekmath,deepseekr1}.
Given a task instruction $x$ and an initial state $s_0$, GRPO samples a group of $K$ trajectories $\{\tau_i\}_{i=1}^{K}$ from the behavior policy $\pi_{\mathrm{old}}$ and computes a trajectory-level advantage via within-group reward normalization.
This advantage is broadcast uniformly across all tokens in $\tau_i$, reinforcing higher-reward trajectories without requiring a learned value function.
However, outcome-only supervision fails to distinguish partial progress among unsuccessful trajectories or differentiate the contributions of individual turns within a trajectory.
Inspired by the progress-based credit assignment in ProCredit~\cite{procredit}, we incorporate verifiable physical task progress to both augment trajectory-level rewards and refine turn-level advantages.

\smallskip \noindent \textbf{Task progress definition.}
We formulate a reusable progress representation for simulated tasks using physical states and geometric measurements accessible from the simulator.
For pick-and-place tasks, we divide manipulation progress into four stages (\emph{approaching}, \emph{grasping}, \emph{lifting}, and \emph{placing}). We define each stage using verifiable physical conditions that encourage the corresponding behavior.
The detailed implementation is described in Appendix~\ref{sec:task-progress-details}.
Let $\mathcal{V}$ denote the task's stage nodes and $c_{v,s}\in[0,1]$ the credit assigned to node $v$ at state $s$, incorporating its local score, prerequisite conditions, and credit-retention rules.
We compute the task progress as $p_s=\sum_{v\in\mathcal{V}}w_v c_{v,s}$, with nonnegative weights satisfying $\sum_{v\in\mathcal{V}}w_v=1$, and set $p_s=1$ upon verified task success.
The same formulation extends to multi-object tasks by combining their stage nodes within the task graph.

\smallskip \noindent \textbf{Reward definition.}
Consider a trajectory $\tau_i$ comprising $T_i$ decision turns.
Let $s_{i,t-1}$ and $s_{i,t}$ denote the environment states immediately before and after turn $t$, respectively, and let $z_i\in\{0,1\}$ indicate terminal task success.
The trajectory-level reward combines terminal success, final task progress, and execution efficiency:
\begin{equation}
    R_i
    =
    z_i
    +
    \alpha_p \cdot p_{s_{i,T_i}}
    +
    \alpha_e \cdot e_i
    ,
    \qquad
    e_i
    =
    z_i \cdot 
    \left(
        1-\min\left(\frac{T_i}{b},1\right)
    \right).
    \label{eq:trajectory_reward}
\end{equation}
Here, $b$ denotes a reference decision-turn budget, while $\alpha_p$ and $\alpha_e$ weight the progress and efficiency terms, respectively.
Gating $e_i$ by $z_i$ incentivizes faster completion on successful trajectories without rewarding premature termination on failed attempts.

For turn-level supervision, we reward the progress gained across each turn and add the success bonus at the terminal turn:
\begin{equation}
    r_{i,t}
    =
    \alpha_p \cdot
    (p_{s_{i,t}} - p_{s_{i,t-1}})
    +
    \mathbf{1}_{t=T_i} \cdot z_i.
    \label{eq:turn_reward}
\end{equation}
Moreover, because positive gains are canceled out by subsequent losses, turn-level progress differences sum strictly to the net progress change across the episode, preventing the policy from exploiting the reward through repetitive motions, such as repeatedly approaching and backing away or grasping and releasing an object.

\smallskip \noindent \textbf{Advantage estimation.}
We compute the trajectory-level advantage $A_i^{\mathrm{traj}}$ by normalizing the trajectory rewards $R_i$ within the sampled group.
However, assigning this uniform advantage to every decision within a trajectory leaves differences in their downstream outcomes unresolved.
We therefore introduce a turn-level advantage to refine credit assignment.
Because a decision can affect both immediate progress and eventual task completion, its immediate reward alone provides an incomplete measure of its contribution.
We therefore use the undiscounted Monte Carlo return $G_{i,t}$, obtained by summing the observed rewards from the current turn to episode termination, so that both subsequent progress and terminal success inform credit assignment~\cite{sutton2018reinforcement}.
We then compute the turn-level  advantage $A_{i,t}^{\mathrm{turn}}$ via within-group normalization over all decision turns pooled from the sampled trajectories:
\begin{equation}
    G_{i,t}
    =
    \sum_{u=t}^{T_i}r_{i,u},
    \quad
    \bar{G}
    =
    \frac{1}{N}
    \sum_{i=1}^{K}\sum_{t=1}^{T_i}G_{i,t},
    \quad
    A_{i,t}^{\mathrm{turn}}
    =
    \frac{G_{i,t}-\bar{G}}
    {\max(\sigma_G,\sigma_{\min})},
    \quad
    N=\sum_{i=1}^{K}T_i.
\end{equation}
Here, $\sigma_G$ denotes the sample standard deviation of the pooled returns, and $\sigma_{\min}>0$ prevents small return differences from being unduly amplified.
The resulting turn-level advantage $A_{i,t}^{\mathrm{turn}}$ provides a turn-specific correction to the trajectory-level baseline, yielding the final turn-level advantage $A_{i,t}$ as:
\begin{equation}
    A_{i,t}
    =
    A_i^{\mathrm{traj}}
    +
    \lambda A_{i,t}^{\mathrm{turn}},
    \label{eq:combined_advantage}
\end{equation}
where $\lambda$ controls the strength of the turn-level correction.
The trajectory term promotes globally effective behavior, whereas the turn term differentiates individual decisions according to their downstream returns.
Every trainable token generated in turn $t$ inherits this combined advantage, ensuring that both reasoning and tool-call tokens receive supervision.

\smallskip \noindent \textbf{Training objective.}
We optimize the PPO-style clipped surrogate objective of GRPO~\cite{ppo, deepseekmath} using the combined turn-level advantages from Eq.~\eqref{eq:combined_advantage}.
For each policy-generated token $y_{i,t,j}$, the importance ratio $\rho_{i,t,j}(\theta)$ is defined as:
\begin{equation}
    \rho_{i,t,j}(\theta)
    =
    \frac{
        \pi_\theta(y_{i,t,j}\mid h_{i,t},y_{i,t,<j})
    }{
        \pi_{\mathrm{old}}(y_{i,t,j}\mid h_{i,t},y_{i,t,<j})
    },
\end{equation}
where $h_{i,t}$ denotes the interaction context available at turn $t$.
Following the Clip-Higher strategy in DAPO~\cite{dapo}, we decouple the lower and upper clipping thresholds by setting $\varepsilon_{\mathrm{high}}>\varepsilon_{\mathrm{low}}$, yielding the training loss:
\begin{equation}
\begin{aligned}
    \mathcal{L}(\theta)
    =
    -\mathbb{E}\Big[
        \min\Big(
            \rho_{i,t,j}(\theta)A_{i,t},
            \operatorname{clip}\big(
                \rho_{i,t,j}(\theta),
                1-\varepsilon_{\mathrm{low}},
                1+\varepsilon_{\mathrm{high}}
            \big)A_{i,t}
        \Big)
    \Big],
\end{aligned}
\end{equation}
where we first average over trainable tokens within each trajectory and then equally across sampled trajectories, with $\varepsilon_{\mathrm{high}} = 0.28$.

\subsection{Tree-Structured Curriculum Learning}

When the initial policy rarely completes full manipulation tasks, binary outcome rewards provide little learning signal~\cite{pear}.
Building on curriculum learning~\cite{curriculum}, we recursively decompose each task into a tree with basic manipulation skills at the leaves and the complete task at root. Training begins at the leaves and unlocks each parent task once the policy meets the success criterion for each of its children. This curriculum facilitates early exploration and lets the policy build on previously learned skills to solve increasingly complex tasks.

\smallskip \noindent \textbf{Task hierarchy.}
We construct a curriculum tree for each complete task by recursively decomposing its objective into simpler, independently trainable subtask objectives, where the root represents the complete task, internal nodes represent intermediate multi-skill objectives, and leaves represent minimal manipulation skills (e.g., placing a bowl on a plate decomposes into picking up the bowl and placing it on the plate).
Each node specifies a task instruction, an initial-state generated via rule satisfying its prerequisites, and a success criterion directly defined by the completion condition of the corresponding task-graph node as described in the task progress definition.
Intermediate progress is computed over the node's objective and dependency subgraph with renormalized weights, providing dense supervision without replacing the Boolean success criterion.

\smallskip \noindent \textbf{Performance-guided node sampling.}
We dynamically adapt the sampling distribution over the curriculum tree based on the policy's demonstrated competence.
Training begins at the leaf nodes, with composite nodes becoming eligible once their prerequisite subtasks are sufficiently mastered, and sampling is balanced across all currently eligible nodes.

For the $j$-th sample at node $n$, we rollout a group of $K$ trajectories and record the success rate $q_{n,j}$.
We consider a sample qualified if $q_{n,j}>\tau$, where $\tau$ is a predefined success-rate threshold.
Let $c_n$ denote the cumulative number of distinct qualified samples at node $n$, with each sample counted at most once.
A composite node becomes eligible for sampling only after each of its immediate children has accumulated at least $c_{\mathrm{unlock}}$ qualified samples.
By requiring verified task completion across distinct initial configurations rather than relying on intermediate progress rewards, this criterion ensures robust prerequisite mastery and prevents premature promotion from isolated successful rollouts.

Unlocking a parent node does not immediately remove its children from training.
Instead, each non-root node remains eligible until its qualification count reaches a higher retirement threshold, $c_{\mathrm{complete}}>c_{\mathrm{unlock}}$.
Consequently, newly unlocked composite tasks are trained concurrently with their prerequisite subtasks, enabling the policy to learn skill composition while continuing to consolidate foundational skills.

Within each eligible non-root node, the sampler selects previously unattempted initial-state samples or retries unqualified ones.
Once unlocked, root nodes remain permanently eligible and are sampled with replacement from their full initial-state pools.
As non-root nodes reach $c_{\mathrm{complete}}$ and retire, training progressively shifts toward complete tasks.

\subsection{Staged Annealing Strategy}

\begin{figure}[!t]
    \centering
    \includegraphics[width=\linewidth]{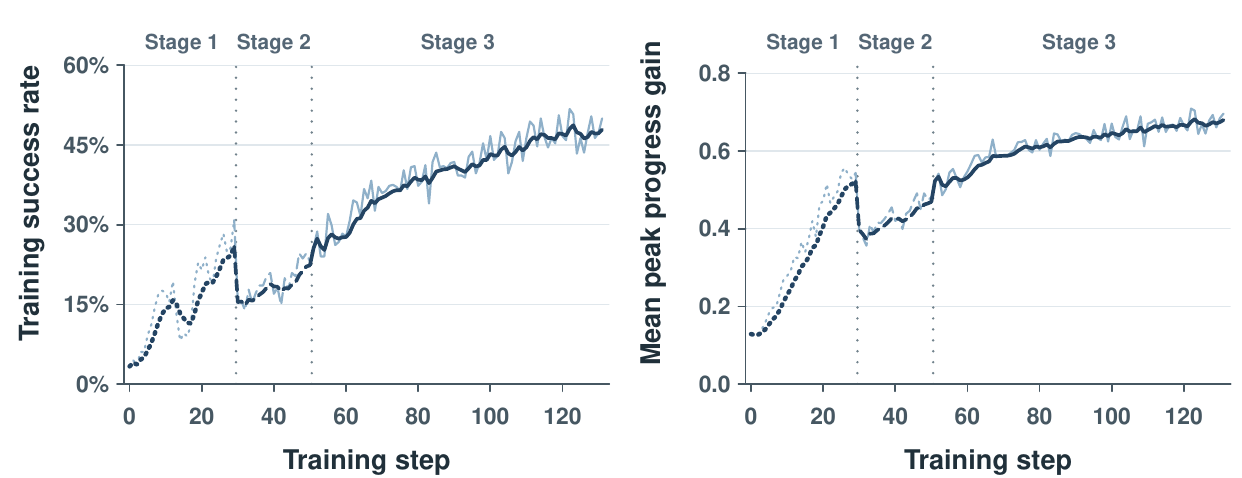}
    \caption{\textbf{Training dynamics of \modelname{}-27B.}
    The left and right panels show episode success rates and mean progress gains at each training step, respectively.}
    \label{fig:neso-training-progress}
\end{figure}

While long interaction contexts and dense progress supervision facilitate early exploration when policy competence is limited, maintaining both throughout training incurs substantial computational cost and risks over-reliance on surrogate rewards.
We therefore adopt a staged annealing strategy that progressively withdraws these forms of training support as the policy matures.
Figure~\ref{fig:neso-training-progress} shows the rollout success rate and mean progress gain across the three training stages.

\smallskip \noindent \textbf{Stage 1: Progress-Guided Bootstrapping.}
Early in training, the policy tends to generate verbose reasoning traces that occupy a substantial portion of the context window.
A generous context budget accommodates this reasoning while preserving the observations, prior actions, and execution feedback needed for multi-step planning and recovery from failed attempts.
Meanwhile, dense progress supervision provides informative distinctions among partially successful trajectories even when terminal completions are infrequent.
This stage establishes foundational manipulation competence and long-horizon task-solving behavior before tighter context constraints are imposed.

\smallskip \noindent \textbf{Stage 2: Context Annealing.}
In the second stage, we tighten the context budget while retaining full turn-level progress supervision.
A shorter context reduces attention computation and KV-cache overhead, accelerating both rollout generation and policy updates.
Because this transition requires the policy to reason and act over a more compact interaction history, keeping dense supervision supplies strong learning signals for rapid adaptation.
In addition, we introduce progress-based early termination.
Prolonged stagnation indicates that the policy has entered an unproductive behavioral loop or a state from which recovery is difficult, making eventual completion unlikely.
We therefore terminate a rollout if its running maximum task progress fails to increase over 20 consecutive decision turns.
This mechanism avoids spending further compute and simulator time on unpromising trajectories, improving training efficiency by approximately 50\%.
The early-termination rule remains active across all subsequent RL stages.

\smallskip \noindent \textbf{Stage 3: Refinement with Outcome Reward.}
Once the policy has acquired sufficient manipulation competence, we maintain the short context budget and remove the turn-level advantage correction $A_{i,t}^{\mathrm{turn}}$.
Although dense supervision facilitates early learning, retaining it at this stage can encourage the policy to exploit imperfections in the proxy reward and converge to narrow reward-seeking behaviors.
Removing this turn-level term eliminates such local incentives, giving the policy greater freedom to discover effective strategies beyond those favored by intermediate shaping.
We also replace final task progress with the maximum progress achieved across the trajectory when computing the trajectory-level reward in Eq.~\eqref{eq:trajectory_reward}.
Peak progress captures the highest level of task advancement reached during execution, even when a subsequent mistake degrades the final state.
It therefore offers a more informative measure of trajectory quality than the terminal state alone, while the success reward continues to distinguish completed tasks from partial achievements.

\subsection{Policy Transfer to a Smaller Model}

\smallskip \noindent \textbf{Stage 4: Trajectory Distillation.} To train a compact policy for resource-constrained hardware, we reuse successful trajectories generated during the RL training of \modelname{}-27B. This yields more than 40k multi-turn rollouts with verified task completion, each containing the visual observations, reasoning traces, tool calls, and execution feedback from the episode. We retain complete interaction histories that fit within 64K tokens and discard rollouts with state or formatting errors, context compression, or excessive regressions in task progress. We remove duplicates based on identical or near-identical initial states and favor trajectories with steady progress. For underrepresented scenes, we relax the intermediate quality filters while retaining the terminal success and length requirements. The resulting dataset $\mathcal{D}_{\mathrm{distill}}$ contains approximately 18{,}000 trajectories used for supervised fine-tuning of Qwen3.5-4B.

\smallskip \noindent \textbf{Stage 5: Continued RL.} Starting from the distilled checkpoint, we continue training on 500 full-task LIBERO-Spatial instances. The model now generates its own trajectories in simulation and learns from the outcomes of its own actions to yield the final \modelname{}-4B policy.
\section{Experimental Results}
\label{sec:experiments}

\subsection{Implementation Details}

\noindent \textbf{Training setup.}
We initialize \modelname{}-27B from Qwen3.8-27B~\cite{qwen38} and post-train it with on-policy reinforcement learning. The curriculum starts with grasping and placement subtasks and introduces full tasks once the policy meets the prerequisite success thresholds. We use turn-level progress supervision in the first two stages and a trajectory reward based on task completion and peak progress in the final stage. We initialize \modelname{}-4B from Qwen3.5-4B~\cite{qwen35blog}, fine-tune it on successful 27B rollouts, and then continue with reinforcement learning. Section~\ref{sec:training_recipe} describes the training recipe.
All RL experiments run on 32 NVIDIA H20 GPUs.
We report H100-equivalent GPU-hours by multiplying H20 GPU-hours by the ratio of H20 to H100 theoretical peak TFLOPS under the same numerical precision.

\smallskip \noindent \textbf{Training data.}
All robot post-training data come from simulation tasks derived from LIBERO-Spatial. The training pool for \modelname{}-27B contains 1{,}500 task and initial-state pairs, evenly split among full tasks, picking, and placement. For \modelname{}-4B, we retain approximately 18{,}000 successful trajectories during RL training of \modelname{}-27B for supervised fine-tuning and use 500 full-task instances for subsequent reinforcement learning.

\smallskip \noindent \textbf{Inference setup.}
Language-model policies receive the task instruction, RGB images, and robot state through a shared harness and issue end-effector translation, rotation, and gripper commands. The core \modelname{} configuration uses no depth inputs, camera calibration, external perception models, or external action policies. Appendix~\ref{sec:implementation} provides the training hyperparameters, inference settings, and detailed evaluation protocols.

\smallskip \noindent \textbf{Baselines and metrics.}
We compare with proprietary language models (GPT-6 Astra), specialist visuomotor policies ($\pi_{0.5}$~\cite{physicalintelligence2025pi05} and Fast-WAM~\cite{yuan2026fast}), and open-weight language models (Qwen3.5-4B~\cite{qwen35blog}, Qwen3.8-27B~\cite{qwen38}, and DeepSeek-V4.1-Flash~\cite{xu2026deepseek}). We report task success rate (SR, \%) across benchmarks and the official process reward (0--100) on RoboDojo.

\smallskip \noindent \textbf{Benchmarks.}
We evaluate \modelname{} on six benchmarks, spanning simulation and real-robot experiments. For in-domain evaluation, we use the Spatial subsets of LIBERO~\citep{libero}, LIBERO-Plus~\citep{fei2026liberoplus}, and LIBERO-PRO~\citep{zhou2025liberopro}. These subsets cover the original Spatial tasks and their perturbed variants. Our out-of-distribution evaluation includes the Goal subsets of the same three benchmarks, LIBERO-Enhance, RoboDojo, and real-robot tasks. The Goal subsets introduce different task objectives, while LIBERO-Enhance varies the objects, placement targets, and scenes, and includes goals that require reasoning from visual cues and physical constraints. RoboDojo~\citep{robodojo} tests transfer to Isaac Sim and expands the action space from single-arm control during training to dual-arm control on the ARX X5. The real-robot experiments further test transfer to a different robot platform and camera viewpoints. Appendix~\ref{app:libero-enhance} describes the construction of LIBERO-Enhance.

\paragraph{Real-robot setup.}
We deploy our policies on an OpenArm robot with two 7-DoF arms and
two-finger grippers.
Observations comprise four RGB views (main, third-person, and two wrist
views), measured end-effector poses, and gripper states.
We wrap our custom robot-control software in an MCP server~(\ref{tab:mcp-tools}) exposing
\texttt{init}, \texttt{get\_observation},
\texttt{get\_environment\_info}, \texttt{move\_to},
\texttt{move\_by}, and \texttt{set\_gripper},
which the Codex harness invokes to observe and control the robot.
End-effector poses are defined at the robot flange and expressed in
a common world frame.
The gripper interface accepts only \texttt{open} and \texttt{close},
mapped internally to jaw-position targets.

\subsection{In-Scenario Performance}

\begin{table*}[!t]
\centering
\caption{\textbf{Success rate (\%) on LIBERO.}
Three Spatial subsets are used for in-domain (\texttt{ID}) evaluation, LIBERO-Goal and LIBERO-Enhance are used for out-of-distribution (\texttt{OOD}) evaluation.
$^{\diamondsuit}$Results retrieved from~\citet{pear}. $^{\heartsuit}$ Results retrieved from~\citet{zhou2026largemultimodalmodels}. Best results within open-weight models are in \textbf{bold} and second best are \underline{underlined}.}
\label{tab:main-results}
\label{tab:main-success}
\setlength{\tabcolsep}{2.2pt}
\renewcommand{\arraystretch}{1.12}
\fontsize{8}{9.5}\selectfont
\def\resultrow{& & & & & & & & & \\}
\def\resultgroup#1{\rowcolor{tableGroup}\multicolumn{10}{@{}l@{}}{\rule{0pt}{2.4ex}\bfseries #1}\\}
\begin{tabular}{@{}>{\raggedright\arraybackslash}p{.21\linewidth}!{\hspace{3pt}\color{black!25}\vrule width 0.6pt\hspace{3pt}}*{3}{>{\centering\arraybackslash}p{\dimexpr(\linewidth-.21\linewidth-18\tabcolsep-13.2pt)/9\relax}}!{\hspace{3pt}\color{black!25}\vrule width 0.6pt\hspace{3pt}}*{6}{>{\centering\arraybackslash}p{\dimexpr(\linewidth-.21\linewidth-18\tabcolsep-13.2pt)/9\relax}}@{}}
\toprule
& \multicolumn{3}{c!{\hspace{3pt}\color{black!25}\vrule width 0.6pt\hspace{3pt}}}{\bfseries LIBERO-Spatial (\texttt{ID})} & \multicolumn{3}{c}{\bfseries LIBERO-Goal (\texttt{OOD})} & \multicolumn{3}{c}{\bfseries LIBERO-Enhance (\texttt{OOD})} \\
\cmidrule(lr){2-4}\cmidrule(lr){5-7}\cmidrule(lr){8-10}
\bfseries Model & Origin & Plus & Pro & Origin & Plus & Pro & Level 1 & Level 2 & Level 3 \\
\midrule
\resultgroup{Proprietary LLMs}
GPT-6 Astra & 82.6\rlap{$^{\diamondsuit}$} & 79.4\rlap{$^{\heartsuit}$} & 93.6 & 80.2\rlap{$^{\diamondsuit}$} & 69.6\rlap{$^{\heartsuit}$} & 79.2 & 80.0 & 92.0 & 84.0 \\
\addlinespace[3pt]
\resultgroup{VLAs / WAMs}
$\pi_{0.5}$ & 98.2 & 89.4 & 68.0 & 97.8 & 77.7 & 53.4 & 28.0 & 32.0 & 4.0 \\
Fast-WAM & 96.6 & 71.3 & 46.7 & 94.7 & 65.3 & 34.2 & 0.0 & 0.0 & 0.0 \\
\addlinespace[3pt]
\resultgroup{Open-weight LLMs}
DeepSeek-V4.1-Flash & 6.0 & 10.1 & 6.0 & 22.0 & 14.5 & 10.0 & 48.0 & 48.0 & 12.0 \\
Qwen3.5-4B & 0.0 & 0.0 & 0.0 & 0.0 & 0.0 & 0.0 & 0.0 & 0.0 & 0.0 \\
Qwen3.8-27B & 0.2 & 1.0 & 0.2 & 3.0 & 4.2 & 3.0 & 12.0 & 12.0 & 0.0 \\
\addlinespace[3pt]
\resultgroup{Ours}
\textbf{\modelname{}-4B} & \textbf{71.6} & \underline{63.6} & \underline{59.2} & \underline{26.6} & \underline{23.0} & \underline{20.8} & \underline{60.0} & \textbf{68.0} & \underline{20.0} \\
\textbf{\modelname{}-27B} & \underline{70.6} & \textbf{67.8} & \textbf{68.2} & \textbf{30.4} & \textbf{26.5} & \textbf{24.4} & \textbf{64.0} & \underline{64.0} & \textbf{36.0} \\
\bottomrule
\end{tabular}
\end{table*}

We first evaluate in-scenario performance on the LIBERO benchmark (Table~\ref{tab:main-results}).
Since \modelname{} is trained exclusively on LIBERO-Spatial, the three LIBERO-Spatial subsets serve as in-distribution (ID) evaluations, while LIBERO-Goal and LIBERO-Enhance assess out-of-distribution (OOD) generalization across unseen objectives, scenes, and reasoning demands.

\smallskip \noindent \textbf{In-distribution performance.}
On original LIBERO-Spatial tasks, our training pipeline drives a dramatic leap from the near-zero base models (Qwen3.8-27B and Qwen3.5-4B) to 70.6\% for \modelname{}-27B and 71.6\% for \modelname{}-4B within a controllable training budget.
This places \modelname{} clearly at the forefront among open-weight language models—far exceeding DeepSeek-V4.1-Flash (6.0\%).
Moreover, compared with frontier proprietary models such as GPT-6 Astra, \modelname{} achieves approaching performance with tens of times fewer parameters.

\smallskip \noindent \textbf{Perturbation robustness.}
Although specialist visuomotor policies achieve high accuracy on the original LIBERO-Spatial tasks owing to extensive expert demonstrations, they degrade sharply under visual, spatial, and linguistic perturbations: $\pi_{0.5}$ drops by 8.8 and 30.2 percentage points on LIBERO-Plus and LIBERO-PRO, while Fast-WAM falls by 25.3 and 49.9 points.
In contrast, \modelname{}-27B loses only 2.8 and 2.4 percentage points under perturbation.
On LIBERO-PRO-Spatial, it matches $\pi_{0.5}$ (68.0\%) and outperforms Fast-WAM by 21.5 points.

\smallskip \noindent \textbf{OOD task and reasoning generalization.}
On LIBERO-Goal, \modelname{}-27B transfers zero-shot to achieve 30.4\%, 26.5\%, and 24.4\% on Origin, Plus, and Pro, respectively, retaining tight perturbation stability (a 3.9--6.0 point drop) and significantly outperforming the base model and DeepSeek-V4.1-Flash across all three splits.
When all methods face genuinely unseen tasks and reasoning requirements on LIBERO-Enhance, specialist policies collapse ($\pi_{0.5}$: 28.0\%, 32.0\%, and 4.0\%; Fast-WAM: 0.0\% across all levels).
In sharp contrast, without ever seeing these scenes or task definitions in training, \modelname{}-27B reaches 64.0\%, 64.0\%, and 36.0\% on Levels~1, 2, and 3—surpassing both DeepSeek-V4.1-Flash (48.0\%, 48.0\%, and 12.0\%) at every level—underscoring its ability to generalize reasoning-driven control to completely novel manipulation tasks.

\smallskip \noindent \textbf{Compact distilled policy.}
\modelname{}-4B exhibits a similar profile of perturbation robustness, task generalization, and reasoning ability. 
It matches \modelname{}-27B on Spatial-Origin (71.6\% vs.\ 70.6\%), retains strong performance in other settings.
This confirms that trajectory distillation followed by RL can compress generalist robot-use capabilities into a lightweight 4B model.

\begin{table*}[!t]
\centering
\caption{\textbf{Zero-shot evaluation on RoboDojo subsets.}
SR denotes the success rate (\%), and \textit{Score} is the process
reward.
Both \modelname{}-4B and \modelname{}-27B are evaluated zero-shot on RoboDojo.
Excluding proprietary LLMs, best results for each metric are in
\textbf{bold}, and second-best results are \underline{underlined}.}
\label{tab:robodojo-results}
\label{tab:expert-transfer}
\setlength{\tabcolsep}{4pt}
\renewcommand{\arraystretch}{1.12}
\fontsize{8}{9.5}\selectfont

\def\resultrow{& & & & & & & & \\}
\def\resultgroup#1{%
  \rowcolor{tableGroup}
  \multicolumn{9}{l}{\rule{0pt}{2.4ex}\bfseries #1}\\
}

\begin{tabular*}{\linewidth}{@{\extracolsep{\fill}}l*{8}{c}@{}}
\toprule
\bfseries Model
& \multicolumn{2}{c}{\shortstack{\bfseries Solve Equation}}
& \multicolumn{2}{c}{\shortstack{\bfseries General Pick-up}}
& \multicolumn{2}{c}{\shortstack{\bfseries Stack Bowls}}
& \multicolumn{2}{c}{\bfseries Average} \\
\cmidrule(lr){2-3}
\cmidrule(lr){4-5}
\cmidrule(lr){6-7}
\cmidrule(lr){8-9}
& \textbf{SR} & \textbf{Score}
& \textbf{SR} & \textbf{Score}
& \textbf{SR} & \textbf{Score}
& \textbf{SR} & \textbf{Score} \\
\midrule

\resultgroup{Proprietary LLMs}
GPT-6 Astra
& 40.0 & \textit{40.0}
& 84.0 & \textit{84.0}
& 62.0 & \textit{66.5}
& 62.0 & \textit{63.5} \\

\addlinespace[3pt]
\resultgroup{Specialist VLAs or WAMs}
$\pi_{0.5}$
& 0.0 & \textit{0.0}
& 0.0 & \textit{0.0}
& 0.0 & \textit{0.0}
& 0.0 & \textit{0.0} \\
Fast-WAM
& 0.0 & \textit{0.0}
& 0.0 & \textit{0.0}
& 0.0 & \textit{0.0}
& 0.0 & \textit{0.0} \\

\addlinespace[3pt]
\resultgroup{Open-weight LLMs}
DeepSeek-V4.1-Flash
& 0.0 & \textit{0.0}
& \underline{30.0} & \underline{\textit{30.0}}
& 0.0 & \underline{\textit{3.0}}
& \underline{10.0} & \underline{\textit{11.0}} \\
Qwen3.5-4B
& 0.0 & \textit{0.0}
& 0.0 & \textit{0.0}
& 0.0 & \textit{0.0}
& 0.0 & \textit{0.0} \\
Qwen3.8-27B
& 0.0 & \textit{0.0}
& 26.7 & \textit{26.7}
& 0.0 & \textit{1.1}
& 8.9 & \textit{9.3} \\

\addlinespace[3pt]
\resultgroup{Ours}
\textbf{\modelname{}-4B}
& 0.0 & \textit{0.0}
& 8.7 & \textit{8.8}
& 0.0 & \textit{0.0}
& 2.9 & \textit{2.9} \\
\textbf{\modelname{}-27B}
& \textbf{11.3} & \textbf{\textit{11.3}}
& \textbf{60.0} & \textbf{\textit{60.8}}
& \textbf{4.0} & \textbf{\textit{5.7}}
& \textbf{25.1} & \textbf{\textit{25.9}} \\

\bottomrule
\end{tabular*}
\end{table*}

\subsection{Cross-Scenario Performance}

Moving beyond in-scenario evaluation within LIBERO, we test a substantially more demanding generalization regime by evaluating \modelname{} zero-shot on RoboDojo and Real-world Tasks without any additional training or adaptation.

\noindent\textbf{RoboDojo.} Unlike our single-arm MuJoCo training setting, RoboDojo introduces an unseen simulator (Isaac Sim), unseen environments, a novel dual-arm embodiment (ARX~X5), and entirely unseen manipulation tasks.
Under this cross-embodiment transfer setting, specialist visuomotor baselines ($\pi_{0.5}$ and Fast-WAM) fail completely since the unaligned action space.
In contrast, as Table~\ref{tab:robodojo-results} shows, \modelname{}-27B substantially outperforms its Qwen3.8-27B backbone, achieving an average success rate of 25.1\%.
Through trajectory distillation and RL, \modelname{}-4B also acquires zero-shot cross-scenario generalization, lifting its Qwen3.5-4B backbone from 0.0\% to 8.7\% on General Pick-up (2.9\% average SR).
Compared with \modelname{}-27B, however, its cross-scenario generalization remains weaker, suggesting that future distillation pipelines should incorporate trajectories covering a broader range of domains.

\begin{figure}[!t]
  \centering
  \includegraphics[width=\linewidth]{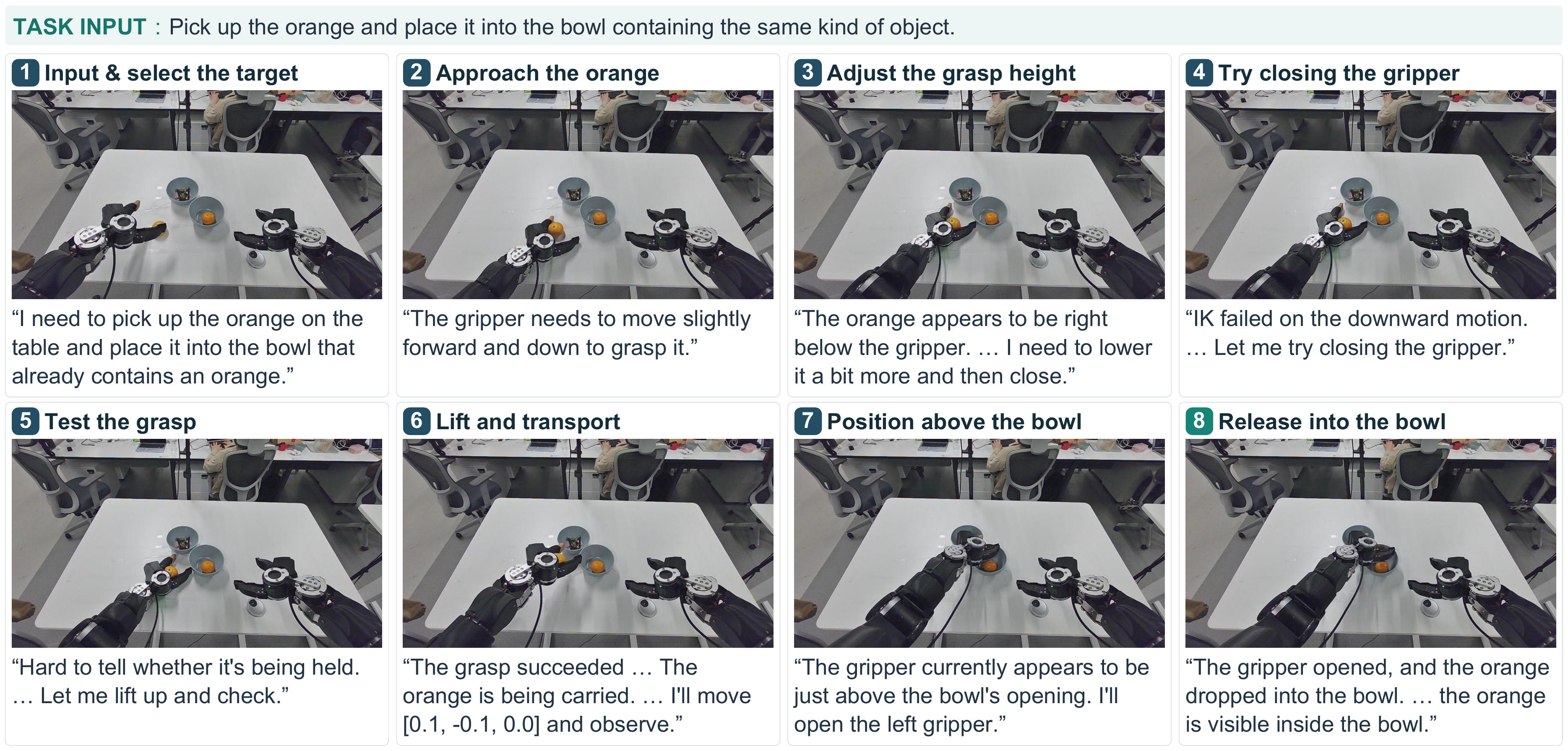}
  \caption{A trajectory of the Category Matching task in real world obtained by \modelname{}-27B.}
  \label{fig:realrobot_category_fit_selection}
\end{figure}

\begin{table*}[!t]
\centering
\caption{\textbf{Real-world evaluation.}
SR denotes success rate, Prog.\ denotes task progress (\%).
\textbf{Bowl Stacking}: pick up one bowl and stack it on another
(Figure~\ref{fig:openarm_3tasks_long}, Case~1).
\textbf{Object Lifting}: identify the red pot among multiple objects,
grasp it, and lift it off the table (Figure~\ref{fig:openarm_3tasks_long}, Case~3).
\textbf{Category Matching}: pick up an orange and place it in the bowl
that already contains oranges (Figure~\ref{fig:realrobot_category_fit_selection}).
\textbf{Container Selection}: choose a suitable container from a bowl
and a pen holder, and place an orange inside (Figure~\ref{fig:openarm_3tasks_long}, Case~2).
}
\label{tab:real-world-results}

\setlength{\tabcolsep}{3pt}
\renewcommand{\arraystretch}{1.12}
\fontsize{8}{9.5}\selectfont

\begin{tabular*}{\linewidth}{@{\extracolsep{\fill}}l*{10}{c}@{}}
\toprule
\bfseries Method
& \multicolumn{2}{c}{\shortstack{\textbf{Bowl Stacking}}}
& \multicolumn{2}{c}{\shortstack{\textbf{Object Lifting}}}
& \multicolumn{2}{c}{\shortstack{\textbf{Category Matching}}}
& \multicolumn{2}{c}{\shortstack{\textbf{Container Selection}}}
& \multicolumn{2}{c}{\bfseries Overall} \\
\cmidrule(lr){2-3}
\cmidrule(lr){4-5}
\cmidrule(lr){6-7}
\cmidrule(lr){8-9}
\cmidrule(lr){10-11}
& SR & Prog.
& SR & Prog.
& SR & Prog.
& SR & Prog.
& SR & Prog. \\
\midrule

GPT-6 Astra
& 2/5 & 40
& 2/5 & 40
& 3/5 & 70
& 3/5 & 70
& 10/20 & 55 \\

DeepSeek-V4.1-Flash
& 0/5 & 0
& 1/5 & 20
& 0/5 & 20
& 0/5 & 0
& 1/20 & 10 \\

\midrule

Qwen3.8-27B
& 0/5 & 0
& 0/5 & 0
& 0/5 & 0
& 0/5 & 0
& 0/20 & 0 \\

\modelname{-27B}
& 5/10 & 60
& 2/10 & 20
& 3/10 & 40
& 2/10 & 35
& 12/40 & 38.8 \\

\bottomrule
\end{tabular*}

\par\smallskip
\end{table*}

\noindent\textbf{Real-world Tasks.} 
Table~\ref{tab:real-world-results} demonstrates transfer from simulation-only post-training to real-world manipulation.
Despite being post-trained only on bowl pick-and-place tasks in LIBERO-Spatial, our model successfully handles scenes, objects, robot embodiments, and task objectives absent from its robot post-training data, without real-robot fine-tuning.
Overall, \modelname{-27B} achieves 30\% success (12/40) and 38.8\% average progress, compared with zero success and progress for Qwen3.8-27B, and succeeds in all four task categories.
On bowl stacking, it achieves 50\% success and 60\% progress, compared with 40\% and 40\% for GPT-6 Astra, although its overall success rate remains lower (30\% versus 50\%).
Figure~\ref{fig:realrobot_category_fit_selection} illustrates this transfer: the model selects a bowl by its contents and uses visual feedback to verify the grasp before placing the orange.
Together, these results suggest that our post-training goes beyond fitting LIBERO-Spatial trajectories, helping bridge the gap between embodied scene understanding and closed-loop robot control.

\subsection{Generalization to Additional Tools}

\begin{table*}[!t]
\centering
\caption{Geometric input plugins to our harness on RoboDojo.
Results are reported as SR (\textit{Score}), where SR is the success rate (\%)
and \textit{Score} is the process score, on a 120-episode subset with
20 episodes per task. Average reports the mean across all six tasks.
Best results for each metric are in \textbf{bold},
and second-best results are \underline{underlined}.}
\label{tab:harness-ablation}
\setlength{\tabcolsep}{4pt}
\renewcommand{\arraystretch}{1.12}
\fontsize{8}{9.5}\selectfont

\begin{tabular*}{\linewidth}{@{\extracolsep{\fill}}l*{7}{c}@{}}
\toprule
\bfseries Configuration
& \shortstack{\bfseries Solve\\\bfseries Equation}
& \shortstack{\bfseries General\\\bfseries Pick-up}
& \shortstack{\bfseries Stack\\\bfseries Bowls}
& \shortstack{\bfseries Classify by\\\bfseries Language}
& \shortstack{\bfseries Classify\\\bfseries Objects}
& \shortstack{\bfseries Put Bottles\\\bfseries in Dustbin}
& \bfseries Average \\
\midrule
\modelname{}-27B
& 10.0 (\textit{10.0})
& 55.0 (\textit{55.0})
& 5.0 (\textit{8.8})
& 0.0 (\textit{3.5})
& 0.0 (\textit{3.0})
& 0.0 (\textit{6.8})
& 11.7(\textit{14.5}) \\
+Calibration
& 25.0 (\textit{25.0})
& \underline{90.0} (\underline{\textit{90.0}})
& 0.0 (\textit{7.5})
& 0.0 (\textit{6.5})
& 0.0 (\textit{5.3})
& 0.0 (\textit{8.8})
& 19.2 (\textit{23.8}) \\
+Depth
& \underline{50.0} (\underline{\textit{50.0}})
& \textbf{100.0} (\textbf{\textit{100.0}})
& \underline{20.0} (\underline{\textit{29.0}})
& \underline{5.0} (\underline{\textit{11.0}})
& \textbf{10.0} (\underline{\textit{24.0}})
& \textbf{5.0} (\textbf{\textit{18.8}})
& \textbf{31.7} (\textbf{\textit{38.8}}) \\
+Depth+Calibration
& \textbf{55.0} (\textbf{\textit{55.0}})
& 80.0 (\textit{80.0})
& \textbf{30.0} (\textbf{\textit{37.5}})
& \textbf{10.0} (\textbf{\textit{19.0}})
& \textbf{10.0} (\textbf{\textit{24.3}})
& 0.0 (\underline{\textit{15.5}})
& \underline{30.8} (\underline{\textit{38.5}}) \\
\bottomrule
\end{tabular*}

\par\smallskip
\raggedright
\end{table*}

Table~\ref{tab:harness-ablation} examines whether \modelname{} retains the ability to use additional tools and interpret geometric information.
Without further training, \modelname{} benefits from both camera-triangulation and depth queries, improving the average success from 11.7\% to 19.2\% and 31.7\%, respectively.
It indicates that \modelname{} can use tools outside training to guide robot decision-making, demonstrating its ability to generalize to new harness beyond its training configuration.
More details about tools, plugins and harness are shown in Appendix~\ref{sec:harness_plugins}.

\begin{figure}[!t]
  \centering
  \includegraphics[width=\linewidth]{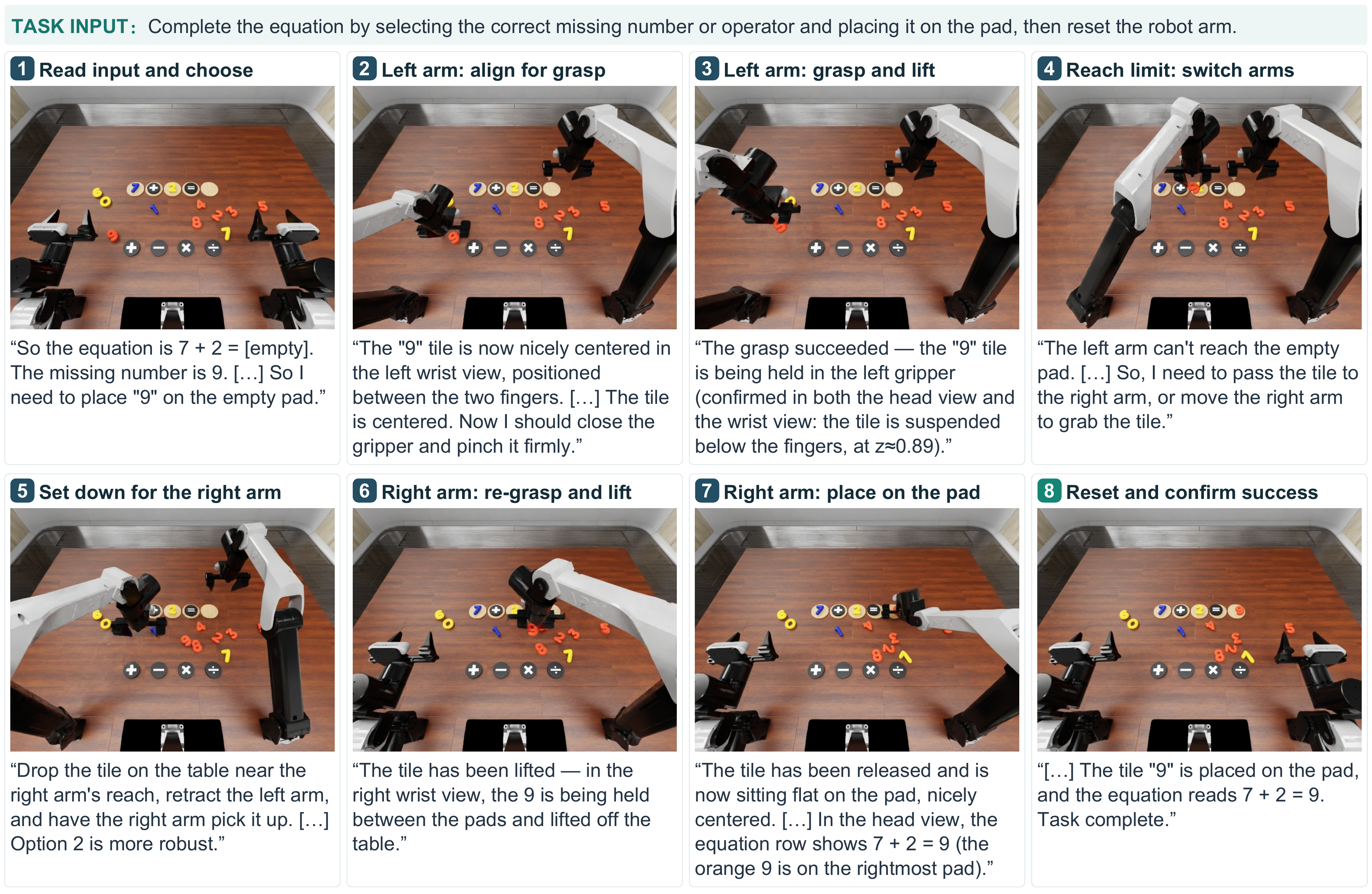}
  \caption{\textbf{A complete trajectory of the Solve Equation task in RoboDojo.} Sub-images 1 to 8 represent eight representative turns. The text below is the "thinking" content of \modelname{}.}
  \label{fig:dojo_fullsuccess}
\end{figure}

\begin{figure}[!t]
  \centering
  \includegraphics[width=\linewidth]{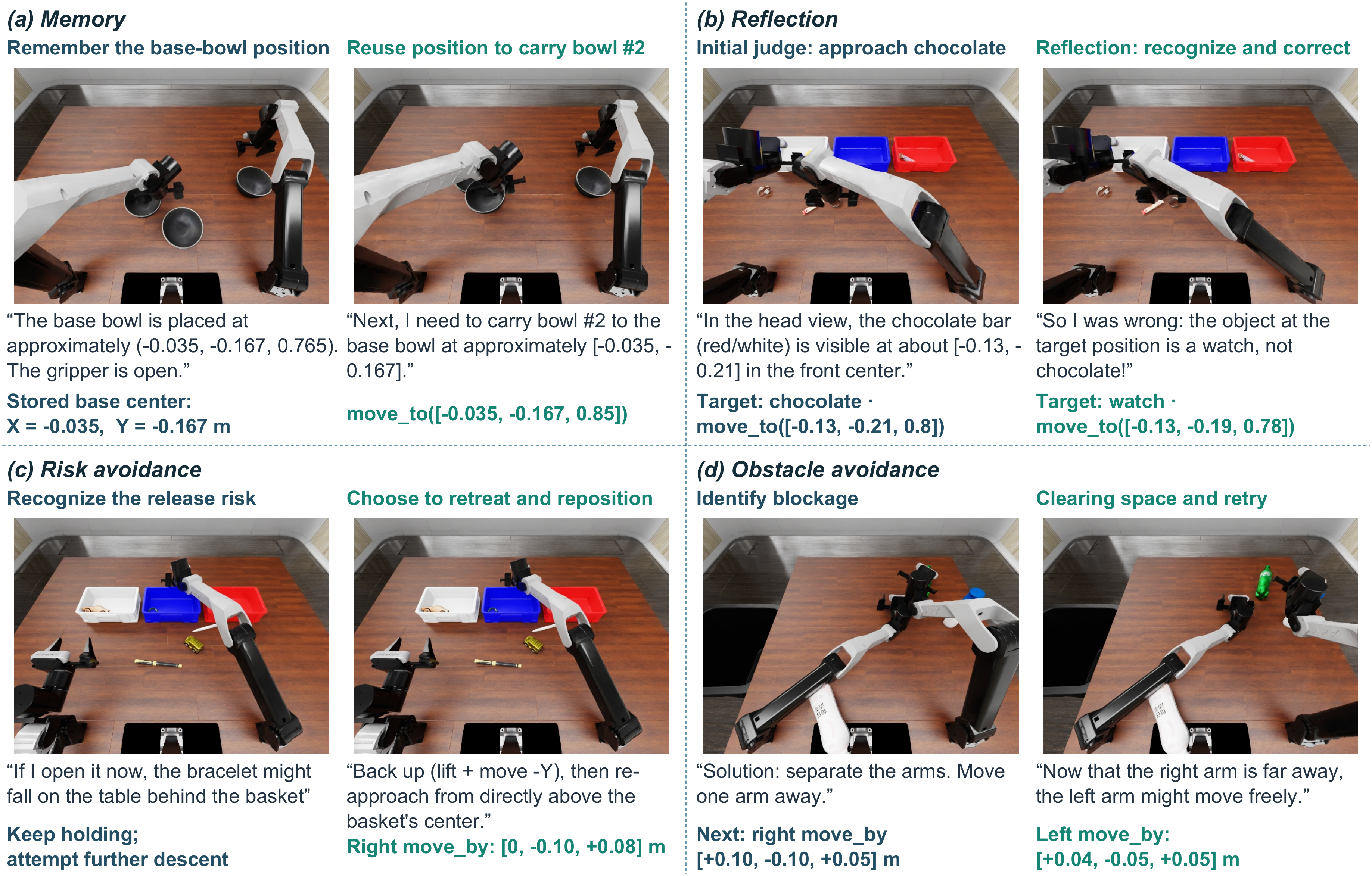}
  \caption{\textbf{Examples of advanced robot-use patterns during robot manipulation.} Paired observations and reasoning excerpts illustrate four patterns: (a) Memory, storing an object’s position and reusing it later; (b) Reflection, revising an incorrect judgement; (c) Risk avoidance, anticipating an unsafe operation and choosing to reposition; and (d) Obstacle avoidance, identifying possible interference and clearing space before retrying.}
  \label{fig:robodojo_reasoning_abcd}
\vspace{-6pt}
\end{figure}

\subsection{Analysis on Learned Patterns}
To understand how \modelname{} enables zero-shot transfer to unseen environments and embodiments, we qualitatively examine representative RoboDojo rollouts and organize the observed behaviors into basic and advanced robot-use patterns.

\smallskip \noindent \textbf{Basic robot-use patterns.}
Figure~\ref{fig:dojo_fullsuccess} illustrates a complete successful trajectory on the Solve Equation task in RoboDojo.
Although \modelname{} is trained exclusively on LIBERO-Spatial, foundational closed-loop skills—including visual object identification, relative offset and orientation estimation, multi-step motion planning, precision grasping, and verified placement—transfer cleanly to this unseen simulator and task.
Rather than replaying memorized action sequences, the policy continuously grounds each command in updated multi-view observations to progress through the task.

\smallskip \noindent \textbf{Advanced robot-use patterns.}
Beyond basic manipulation primitives, \modelname{} exhibits higher-level reasoning behaviors that are critical for reliable physical execution in unstructured settings:
(1)~\textit{Hand-switching} (steps 4--7 of Figure~\ref{fig:dojo_fullsuccess}): despite being trained solely on a single-arm robot, \modelname{} dynamically selects and alternates between the left and right arms according to workspace reachability, generalizing cleanly to dual-arm coordination;
(2)~\textit{Spatial memory} (Figure~\ref{fig:robodojo_reasoning_abcd} a): the policy retains previously observed object locations across turns and retrieves them later when targets leave the immediate field of view;
(3)~\textit{Self-reflection and replanning} (Figure~\ref{fig:robodojo_reasoning_abcd} b): when visual feedback reveals an inaccurate estimate or failed attempt, the policy explicitly revises its judgment and adjusts its plan instead of repeating ineffective actions; and
(4)~\textit{Risk and obstacle avoidance} (Figure~\ref{fig:robodojo_reasoning_abcd} c, d): the policy anticipates unsafe operations or potential collisions, proactively repositioning the end-effector and clearing surrounding interference before retrying.
Together, these qualitative cases indicate that \modelname{} grounds the base model's reasoning in physical feedback, eliciting reusable decision-making patterns potential for complex manipulation tasks.

\begin{figure}[!t]
    \centering
    \includegraphics[width=\linewidth]{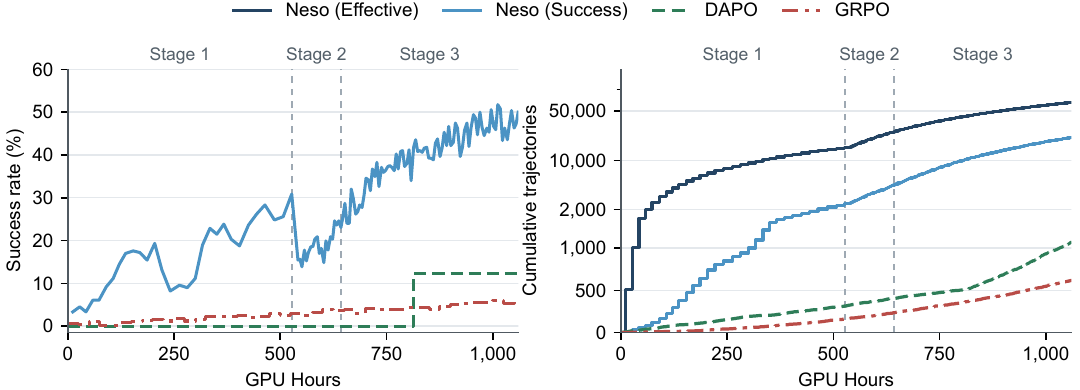}
    \caption{\textbf{\modelname{}-27B training efficiency.}
    The left panel shows success rate during training, and the right shows cumulative counts. For all RL method, we count effective trajectories with a nonzero training signal and also report the count of successful trajectories.}
    \label{fig:neso-training-efficiency}
\end{figure}

\subsection{Analysis on Efficiency}

\paragraph{Training efficiency.}
Sparse terminal rewards make long-horizon robot tasks costly to learn, particularly when the initial policy rarely succeeds. \modelname{} uses intermediate task progress to supervise trajectories that fall short of full completion and terminates stalled rollouts early. To evaluate the resulting training efficiency, we compare \modelname{}-27B with GRPO and DAPO by tracking the rate and cumulative number of trajectories that provide a training signal over a common budget of H100-equivalent GPU hours (Figure~\ref{fig:neso-training-efficiency}). At the same compute budget, \modelname{}-27B accumulates substantially more trajectories that provide a training signal than either baseline. Its rate of fully successful rollouts also rises over training. For GRPO, sparse successes leave many groups with identical failure rewards and thus no reward-based contrast for a policy update. DAPO filters out these groups through dynamic sampling, but must continue sampling until it collects enough groups with mixed outcomes to form an update batch. When such groups are rare, this delays the first updates and makes early exploration costly. Progress supervision allows \modelname{} to learn from partial task execution during this period, while early termination limits the compute spent on stalled attempts.

\begin{wraptable}{r}{0.5\textwidth}
    \vspace{-13.0pt}
    \centering
    \caption{\textbf{Inference efficiency on LIBERO-Spatial trajectories.}}
    \vspace{-5pt}
    \label{tab:libero-spatial-inference-efficiency}
    \setlength{\tabcolsep}{3pt}
    \renewcommand{\arraystretch}{1.05}
    \fontsize{7.5}{9}\selectfont
    \begin{tabular*}{\linewidth}{@{\extracolsep{\fill}}lrrr@{}}
        \toprule
        \shortstack[l]{\textbf{Model}\\\phantom{x}} & \shortstack[r]{\textbf{Tokens}\\\textbf{/ step}} & \shortstack[r]{\textbf{Tokens}\\\textbf{/ traj.}} & \shortstack[r]{\textbf{Avg.}\\\textbf{steps}} \\
        \midrule
        \mbox{GPT-6 Astra} & 266 & 49{,}087 & 35 \\
        \mbox{DeepSeek-V4.1-Flash} & 2{,}254 & 114{,}940 & 51 \\
        \mbox{\textbf{\modelname{}-4B}} & 200 & 21{,}564 & 25 \\
        \mbox{\textbf{\modelname{}-27B}} & 450 & 42{,}001 & 42 \\
        \bottomrule
    \end{tabular*}
    \vspace{-10pt}
\end{wraptable}
\paragraph{Inference efficiency.}
We evaluate both \modelname{} variants on LIBERO-Spatial, measuring generated tokens per turn, total tokens per trajectory, and average interaction steps across completed episodes (Table~\ref{tab:libero-spatial-inference-efficiency}).
\modelname{}-4B reduces total token usage per trajectory by 48.7\% relative to \modelname{}-27B (21{,}564 vs.\ 42{,}001), driven by both shorter per-turn outputs (200 vs.\ 450 tokens) and fewer steps per episode (25 vs.\ 42).
Such gains are particularly valuable for closed-loop robot control, where even modest per-step savings compound over long sequences of model calls.

\subsection{Performance on General Benchmarks}
\begin{figure}[!t]
    \centering
    \includegraphics[width=\linewidth]{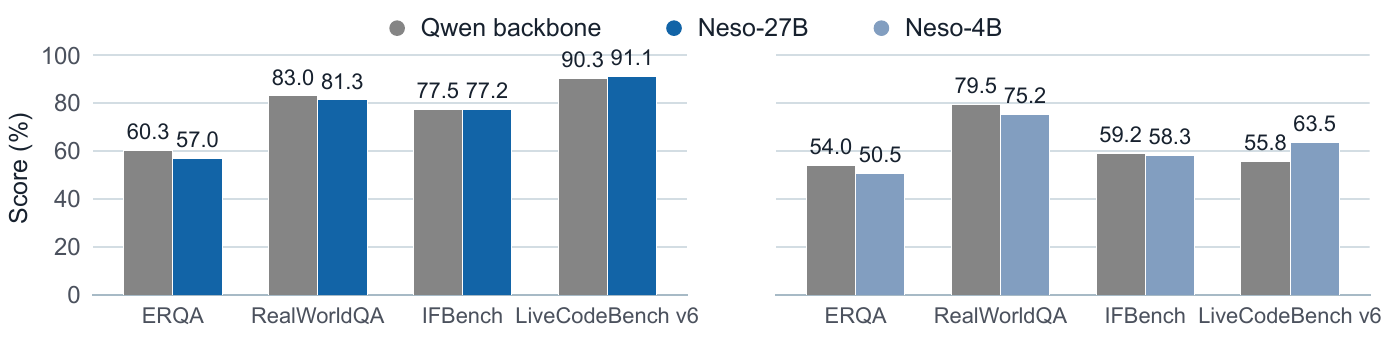}
    \caption{\textbf{General benchmark performance before and after robot-use post-training.}
We compare the Qwen backbones with \modelname{}-27B (left) and \modelname{}-4B (right) on four general benchmarks. Numbers above the bars indicate scores (\%).}
    \label{fig:general-benchmarks}
\end{figure}

We evaluate whether learning robot manipulation through interaction preserves the broader capabilities of the Qwen backbones. We test both \modelname{} variants on ERQA and RealWorldQA for visual question answering, IFBench for instruction following, and LiveCodeBench v6 for coding (Figure~\ref{fig:general-benchmarks}). Relative to their respective backbones, the two variants score within 4.34 percentage points on ERQA and RealWorldQA and within one point on IFBench. Both also improve on LiveCodeBench v6, gaining 0.75 percentage points at 27B and 7.68 points at 4B. Together with the gains in manipulation, these results show that RL-based post-training can teach a general-purpose model to operate a robot without expert demonstrations while retaining much of its performance on general benchmarks.

\section{Related Works}
\label{sec:related_work}

\subsection{Robot-Specific Foundation Models}

While visuomotor imitation learning methods such as Diffusion Policy~\cite{chi2023diffusionpolicy} and ACT~\cite{zhao2023act} map observations directly to actions, their generalization is limited by scarce physical demonstration data.
To address this, vision-language-action (VLA) models adapt pretrained foundation models to control via autoregressive action prediction (RT-2~\cite{brohan2023rt2}, OpenVLA~\cite{kim2024openvla}), flow-based generation ($\pi_0$~\cite{black2024pi0}), or heterogeneous co-training ($\pi_{0.5}$~\cite{physicalintelligence2025pi05}).
Relatedly, world action models (WAMs) such as DreamZero and LingBot-VA jointly predict future observations and actions to transfer video dynamical priors into control~\cite{ye2026dreamzero,li2026lingbotva}.

Despite strong pretraining priors, grounding these models in executable behavior still relies on limited robot-action supervision.
Robustness benchmarks such as LIBERO-PRO~\cite{zhou2025liberopro} and Plus~\cite{fei2026liberoplus} expose severe performance drops under perturbations to goals, objects, initial states, viewpoints, and instructions.
Zero-shot generalization is even harder, with sharper degradation on unseen manipulation tasks~\cite{zhou2025agnostos,zhang2024vlabench} and novel robot embodiments~\cite{yan2026zeta,morgan2026colosseumv2}.

\subsection{General Foundation Models for Robot Manipulation}

Unlike specialized VLAs, frontier foundation models deployed as closed-loop agents—such as GPT-6 Astra~\cite{zhang2026unexpected}, Gemini 4 Argon~\cite{rao2026gemini4robotics}, and Claude Opus 5.5~\cite{chen2026amp}—achieve strong zero-shot manipulation by generating end-effector commands and self-correcting over multi-turn feedback.
However, closed weights, latency, and API costs hinder customization and local deployment, motivating open-source efforts along two directions:

\smallskip \noindent \textbf{Harness design.}
Robot-use harnesses bridge VLM reasoning and physical control via:
(1) \textit{geometric grounding} with depth, calibration, or coordinate overlays~\cite{huang2023voxposer,yi2026easg,unirobotagent,zhou2026largemultimodalmodels};
(2) \textit{external perception} such as SAM-based segmentation~\cite{yang2026ora,pyrua}; and
(3) \textit{control abstractions} including programmatic APIs~\cite{liang2022codeaspolicies}, motion primitives~\cite{chen2026showharness}, and callable policies~\cite{zhang2026harnessvla}, while also managing execution history, retries, and observation filtering~\cite{pyrua,unirobotagent}.
Yet keeping the VLM frozen bottlenecks spatial grounding and embodied reasoning, forcing reliance on external modules and privileged inputs.

\smallskip \noindent \textbf{Fine-tuning open-weight models.}
Another line of work strengthens embodied reasoning and control via simulation reinforcement learning (RL).
Early approaches such as AgenticRoboRL~\cite{agenticroborl}, PyRUA-Lean Coder~\cite{pyrua}, and ZAP~\cite{zap}, still operate within harnesses relying on external dependencies, including fixed perception/execution modules, Python primitives, frozen VLAs, or segmentation-assisted 3D depth.
The recent work PEAR~\cite{pear} directly applies vanilla DAPO in simulation to learn robot control.
However, relying solely on sparse outcome rewards incurs high computational cost when the initial policy rarely succeeds.
In contrast, our \modelname{}-RL framework substantially improves training and rollout efficiency, enabling effective policy learning from weak initial models without external dependencies.

\subsection{Reinforcement Learning}

\smallskip \noindent \textbf{RL for robotic manipulation.}
Reinforcement learning (RL) has advanced robotic manipulation via real-world interaction~\cite{qtopt,serl,hil_serl} and sim-to-real transfer~\cite{learning_dexterity}.
More recently, RL has pushed pretrained VLAs beyond demonstration coverage through online optimization with learned process rewards (VLA-RL~\cite{vlarl}), unified simulation frameworks (RLinf-VLA~\cite{rlinf_vla}), and RECAP-based integration of demonstrations, autonomous rollouts, and expert corrections ($\pi^{*}_{0.6}$~\cite{pistar06}).
These gains in interaction-driven refinement motivate analogous optimization for reasoning-based robot control.

\smallskip \noindent \textbf{RL for large language models.}
In parallel, RL elicits LLM reasoning from outcome rewards without dense supervision—exemplified by DeepSeek-R1~\cite{deepseekr1} and GRPO~\cite{deepseekmath}, with DAPO~\cite{dapo} and SAPO~\cite{sapo} further improving stability and exploration.
Beyond single turns, agentic RL trains models to invoke tools and adapt plans over multi-turn environment feedback (e.g., Search-R1~\cite{search_r1}, WebRL~\cite{webrl}), a paradigm now standard in foundation-model post-training~\cite{kimi_k2,glm5} and directly transferable to closed-loop manipulation.

Our work bridges these directions within the agentic paradigm: unlike visuomotor RL, we optimize a language policy that reasons over interaction histories and issues tool calls; unlike response-level RL, actions are grounded in physical progress. To address sparse rewards and costly rollouts under weak initial policies, we combine verifiable progress supervision, a dependency-based curriculum, and staged context and supervision annealing.

\section{Limitations and Future Horizons}
\label{sec:limitations}

Constrained by compute, our exploration is limited to training on a single task suite.
Even so, this limited training already yields zero-shot generalization across scenes and tasks, and even transfers from simulation to the real world, suggesting that scaling up training can further strengthen generalization.
We therefore identify two key future directions: larger-scale scaling of models and training environments, and improved execution efficiency.

\smallskip \noindent \textbf{Model scaling.}
Our base models are relatively small, which bounds their reasoning and generalization capacity.
Scaling to larger backbones is a promising path to stronger performance.
Moreover, as general-purpose models, they are not specialized for physical-world understanding.
Continued training before RL can strengthen egocentric perception, spatial understanding, and localization.

\smallskip \noindent \textbf{Environment, task, and embodiment scaling.}
Scaling diversity across scenes, tasks, and embodiments is essential for developing generalist policies.
This can be achieved by agent-driven automatic generation of simulated environments and tasks, and by extending reinforcement learning to real robots to close the sim-to-real gap.

\smallskip \noindent \textbf{Efficiency.}
Multi-turn reasoning incurs inference latency that limits reactivity in fast or contact-rich interactions.
A dual-system architecture that pairs our policy as a high-level planner (System~2) with a high-frequency visuomotor policy (System~1) can reduce control latency while preserving long-horizon reasoning.

\section{Conclusion}
\label{sec:conclusion}

Our work shows that reinforcement learning from simulated interaction can teach a general-purpose LLM to act directly as a robot policy, without expert demonstrations or an external action policy. In \modelname{}, the introduction of verifiable physical progress allows the policy to learn even when full-task successes are rare. With a tree-structured curriculum, the policy practices simple manipulation separately before attempting full tasks, making exploration more tractable. In the later stages, training shifts toward completing tasks under trajectory-level supervision, and successful rollouts provide the experience used to train the compact \modelname{}-4B policy. Crucially, the 27B policy generalizes beyond its training environment. Trained on single-arm manipulation in LIBERO-Spatial, \modelname{}-27B transfers to a dual-arm interface in RoboDojo and carries out instructed tasks on a physical robot without further training. These findings point to a path toward more general embodied policies: broadening the range of tasks and robots encountered during simulated interaction may allow a single policy to serve a wider range of physical platforms.

% BibTeX: edit references.bib; entries are numbered by first citation.
\bibliographystyle{colm2026_conference}
\bibliography{references}

\clearpage
\appendix
\section*{Appendix}\addcontentsline{toc}{section}{Appendix}

\section{Contributors}
\label{app:contributors}

\noindent\textbf{Core contributors:} 
Kehan Li, Kun Xiang, Zesen Cheng, Pengchong Qiao, Minghao Zhu, Bohan Hou, Xin Li.\\
\textbf{Contributors:} Minghua~Zeng, Siteng~Huang, Yaxi~Zhao, Xu~Wang, Siheng~Li.\\
\textbf{Senior advisory:} Chengju~Liu, Jianfei~Yang, Deli~Zhao, Mingxiu~Chen.

\section{Robot Interaction Harness}
\label{app:harness}

\subsection{Core Agent Loop}

Our harness is developed on top of Codex CLI~\cite{codexcli} and follows the interleaved reasoning-and-acting structure of ReAct~\cite{react}.
At each turn, the policy reasons over the task instruction and interaction history, generates tool calls, and incorporates the resulting observations and execution feedback into the context for subsequent decisions.
To support extended interaction, we use Codex's native context-compaction mechanism to summarize the preceding history when the configured context threshold is reached, allowing the episode to continue within the available context budget without resetting the physical environment.
The context window, compaction threshold, and permitted number of compaction operations are configurable for each training or evaluation setting.
We retain the same base prompt used by the Codex agent runtime and provide the robotic task through the user instruction.
A representative task instruction is shown below:
\begin{robotcode}[robottext]{Example Task Instruction}
Connect to the configured MCP server `robot` and use
its tools to control the robot and complete this task:

Pick up the black bowl and place it on the plate.
\end{robotcode}

\subsection{Robot Interaction Interfaces}
\label{app:harness-interfaces}

Embodiment-specific capabilities are exposed through a registered Model Context Protocol (MCP)~\cite{mcp} server.
Rather than prescribing manipulation sequences or delegating control to an external planner, the harness provides a minimal closed-loop interface in which the policy decides when to query observations and which robot primitives to invoke.
Single-arm setups use unprefixed field names (e.g., \texttt{eef\_position}, \texttt{eef\_rotation\_deg}, \texttt{gripper}), whereas dual-arm embodiments add \texttt{left\_} and \texttt{right\_} prefixes (e.g., \texttt{left\_eef\_position}, \texttt{right\_gripper}) so either or both arms can be controlled.
Unless noted otherwise, the examples below illustrate the single-arm schema with synthetic values.

The server exposes six tools whose JSON schemas are generated automatically for the active backend and arm configuration.
Table~\ref{tab:mcp-tools} summarizes all six tools, followed by the definitions of the \texttt{environment\_info}, \texttt{observation}, and \texttt{action} structures they exchange.
Below, we detail the three core structures referenced in Table~\ref{tab:mcp-tools}: \texttt{environment\_info}, \texttt{observation}, and the \texttt{action} semantics underlying \texttt{move\_by}, \texttt{move\_to}, and \texttt{set\_gripper}.

\begin{table}[!htbp]
    \centering
    \caption{Summary of the six MCP tools exposed by the robot interaction server.}
    \label{tab:mcp-tools}
    \setlength{\tabcolsep}{4pt}
    \renewcommand{\arraystretch}{1.12}
    \fontsize{8}{9.5}\selectfont
    \begin{tabular*}{\linewidth}{@{\extracolsep{\fill}}>{\raggedright\arraybackslash}p{.19\linewidth}>{\raggedright\arraybackslash}p{.24\linewidth}>{\raggedright\arraybackslash}p{.22\linewidth}>{\raggedright\arraybackslash}p{.29\linewidth}@{}}
        \toprule
        \bfseries Tool & \bfseries Arguments (Single-Arm) & \bfseries Return Payload & \bfseries Key Semantics \\
        \midrule
        \texttt{init} & \texttt{\{\}} (empty) & \texttt{environment\_info}, initial \texttt{observation} & Must be called first, once per episode (repeats rejected). \\
        \texttt{get\_environment\_info} & \texttt{\{\}} (empty) & \texttt{environment\_info} & Read-only; returns units, cameras, and frame conventions. \\
        \texttt{get\_observation} & \texttt{\{\}} (empty) & Multimodal \texttt{observation} & Read-only; queries state and images without advancing physics. \\
        \texttt{move\_by} & \texttt{eef\_position\_delta?}, \texttt{eef\_rotation\_delta\_deg?} & Multimodal \texttt{observation} & Relative EEF pose target from entry state; $\ge 1$ arg required. \\
        \texttt{move\_to} & \texttt{eef\_position?}, \texttt{eef\_rotation\_deg?} & Multimodal \texttt{observation} & Absolute EEF pose target in declared frame; $\ge 1$ arg required. \\
        \texttt{set\_gripper} & \texttt{gripper}: \texttt{"open" | "close"} & Multimodal \texttt{observation} & Discrete gripper command while holding current EEF pose. \\
        \bottomrule
    \end{tabular*}
    \par\smallskip
    \raggedright
    \footnotesize
    A trailing \texttt{?} marks optional fields; omitted pose components retain their call-entry measured values, and omitted gripper or motion targets preserve prior gripper setpoints.
    \vspace{-10pt}
\end{table}

\smallskip \noindent \textbf{Environment Information.}
The \texttt{environment\_info} payload provides the static embodiment conventions needed to interpret observations and issue commands: the robot type (\texttt{robot\_type}), camera names and viewpoint descriptions (\texttt{images}), units (\texttt{position\_unit} in meters, \texttt{rotation\_unit} in degrees), optional maximum gripper opening (\texttt{gripper\_max\_opening\_m}), and \texttt{coordinate\_system}.
Backend construction parameters, reset arguments, and task-evaluation internals are omitted.

Because coordinate origins differ across platforms—LIBERO uses the robot mounting base and RoboDojo uses a shared scene frame—\texttt{coordinate\_system} states the frame definition explicitly.
Within this frame, positions track the measured \texttt{grip\_site}, and orientations use fixed-axis XYZ Euler angles $[r_x, r_y, r_z]$ in degrees under the right-hand rule (rotations applied sequentially around fixed $X$, $Y$, and $Z$ axes).
Observations and \texttt{move\_to} use this absolute convention, whereas \texttt{move\_by} applies a relative rotation matrix to the current orientation rather than adding Euler angles component-wise.

\begin{robotcode}[robotresponse]{Example Environment Information}
{
  "environment_info": {
    "robot_type": "single_franka",
    "images": {
      "main": "Fixed external agentview camera looking across the tabletop ...",
      "wrist": "Eye-in-hand camera mounted on the robot wrist, moving with ..."
    },
    "position_unit": "m",
    "rotation_unit": "deg",
    "gripper_max_opening_m": 0.079,
    "coordinate_system": {
      "arms": ["left"],
      "handedness": "right",
      "positive_rotation": "right_hand_rule",
      "definition": "EEF poses use the robot's measured mounting base as (0,0,0); +X forward, +Y left, +Z upward ...",
      "rotation_definition": "[rx,ry,rz] are Euler degrees about fixed reference-frame axes, applied X then Y then Z ...",
      "action": {
        "position_order": ["x", "y", "z"],
        "rotation_order": ["rx", "ry", "rz"]
      },
      "robot_base_positions_m": {
        "left": [0.0, 0.0, 0.0]
      }
    }
  }
}
\end{robotcode}

\smallskip \noindent \textbf{Observation.}
Each \texttt{observation} pairs a measured proprioceptive \texttt{state} with multimodal camera \texttt{images}.
The state contains the 3D end-effector position (\texttt{eef\_position}, in meters), 3D fixed-axis XYZ Euler orientation (\texttt{eef\_rotation\_deg}, in degrees), and measured gripper opening (\texttt{gripper}, in meters or backend-normalized units).
All state values are physical measurements rather than echoed commands, enabling the policy to detect discrepancies between requested and realized motion; similarly, gripper opening measures finger separation rather than grasp success.

In accordance with the MCP multimodal format, RGB frames (such as the external \texttt{main} view and wrist-mounted \texttt{wrist} view in LIBERO) are returned as separate \texttt{image} content blocks, while the \texttt{text} JSON block carries only the state and image metadata without Base64 pixel data.
Thus, visual observations enter directly through the VLM's vision encoder.
Because every action tool (\texttt{init}, \texttt{move\_by}, \texttt{move\_to}, \texttt{set\_gripper}) returns an updated \texttt{observation}, separate \texttt{get\_observation} calls are only needed when re-inspecting the scene without acting.

\begin{robotcode}[robotresponse]{Example Observation Text Payload and Multimodal Envelope}
// Text content block (JSON observation)
{
  "state": {
    "eef_position": [0.42, -0.08, 0.21],
    "eef_rotation_deg": [180.0, 0.0, 90.0],
    "gripper": 0.032
  },
  "images": {
    "main": {"mimeType": "image/png", "width": 256, "height": 256},
    "wrist": {"mimeType": "image/png", "width": 256, "height": 256}
  }
}

// MCP response envelope
{
  "content": [
    {"type": "text", "text": "<JSON observation>"},
    {"type": "image", "mimeType": "image/png", "data": "<encoded main-view PNG>"},
    {"type": "image", "mimeType": "image/png", "data": "<encoded wrist-view PNG>"}
  ],
  "isError": false
}
\end{robotcode}

\smallskip \noindent \textbf{Action.}
The policy issues high-level task-space and gripper commands through \texttt{move\_by}, \texttt{move\_to}, and \texttt{set\_gripper}.
For \texttt{move\_to}, the arguments specify the absolute target position and orientation directly in the declared reference frame.
For \texttt{move\_by}, the target pose is computed once at call entry from the current measured pose—adding the position offset to the entry position and applying the incremental rotation to the entry orientation—rather than accumulating increments step by step.
In both cases, omitted pose fields keep their call-entry measured values, and active gripper targets remain unchanged.

An environment adapter translates each policy action into the backend's native coordinate frame and executes the corresponding multi-step controller sequence within a single MCP call.
Depending on the backend, end-effector motion is realized through smooth trajectory interpolation, without built-in collision avoidance—so choosing collision-free intermediate waypoints remains the policy's responsibility.
For \texttt{set\_gripper}, discrete \texttt{"open"} and \texttt{"close"} commands actuate the fingers while holding the current end-effector pose.

\subsection{Extensibility}
\label{sec:harness_plugins}

Built atop Codex CLI~\cite{codexcli}, our harness inherits a modular extension mechanism based on \emph{skills} and \emph{plugins}, decoupling optional capabilities and embodiment backends from the core agent loop.
Specifically, \emph{skills} inject reusable procedural guidance and domain conventions into the agent context, \emph{plugins} package auxiliary callable tools together with their usage instructions and session lifecycle hooks, and dedicated MCP servers connect diverse robot embodiments or simulators behind a unified observation-and-control interface.
Leveraging this plugin mechanism, we integrate external tools at deployment to validate both the modular extensibility of our harness and the general tool-use capability retained by the post-trained model.
To determine which auxiliary capabilities are most valuable to expose, we first ablate key modules across representative existing harnesses, and then instantiate the most impactful capability class as plug-and-play plugins within our framework.

We ablate key modules across two representative tool-augmented harnesses—RoboRSI~\cite{roborsi} and \texttt{uni-robot-agent}~\cite{unirobotagent}—on a shared 40-episode LIBERO subset (Tables~\ref{tab:rsi-grid} and~\ref{tab:uni-grid}).
Across both harnesses, 3D spatial localization grounded in sensor and camera priors contributes substantially more than reusable skill libraries or standalone 2D perception: disabling depth and camera calibration causes the sharpest performance collapse even when detectors, segmentation models, or skills remain active, whereas retaining calibrated multiview triangulation without depth still preserves meaningful localization utility.
These results indicate that scene-prior-assisted 3D localization—via RGB-D projection when depth is available, and calibrated multiview triangulation when only RGB views are present—is the most valuable tool extension for bridging 2D perception and 3D robot control.
Motivated by this finding, we implement two plug-and-play geometric localization plugins on our harness—covering both RGB-D and RGB-only calibrated setups—while leaving target selection and motion decisions entirely to the policy:

\begin{table}[!htbp]
    \centering
    % Typeset both captions, then pad the shorter one so both share the same height.
    \setbox0=\vbox{\hsize=0.485\linewidth \linewidth=\hsize \parindent=0pt
        \caption{Component ablations on RoboRSI~\cite{roborsi} (40 LIBERO episodes). Disabled modules are removed in direct and fallback calls; VLM pointing and primitive tools remain active.}
        \label{tab:rsi-grid}}%
    \setbox2=\vbox{\hsize=0.485\linewidth \linewidth=\hsize \parindent=0pt
        \caption{Component ablations on uni-robot-agent~\cite{unirobotagent} (40 LIBERO episodes). Removing depth retains multiview triangulation; also removing calibration leaves only primitive tools.}
        \label{tab:uni-grid}}%
    \dimen0=\ht0 \advance\dimen0 by \dp0
    \dimen2=\ht2 \advance\dimen2 by \dp2
    \ifdim\dimen2>\dimen0 \dimen0=\dimen2 \fi
    \noindent\hbox to \linewidth{%
        \vbox to \dimen0{\box0\vfil}\hfill\vbox to \dimen0{\box2\vfil}}%
    \par\nointerlineskip
    \begin{minipage}[t]{0.485\linewidth}
        \vspace{0pt}
        \centering
        \fontsize{8}{9.5}\selectfont
        \setlength{\tabcolsep}{2pt}
        \renewcommand{\arraystretch}{1.12}
        \begin{tabular*}{\linewidth}{@{\extracolsep{\fill}}lrr@{}}
            \toprule
            \bfseries Removed & \bfseries Success (\%) & \bfseries $\Delta$ (pp) \\
            \midrule
            None (reference) & 12.5 & Ref. \\[2.13pt]
            Depth + calibration & 0.0 & $-12.5$ \\[2.13pt]
            Detector (OWLv2) & 2.5 & $-10.0$ \\[2.13pt]
            Segmentation (SAM) & 5.0 & $-7.5$ \\[2.13pt]
            Detector + segmentation & 0.0 & $-12.5$ \\[2.13pt]
            Geometry + OWLv2 + SAM & 0.0 & $-12.5$ \\
            \bottomrule
        \end{tabular*}
    \end{minipage}%
    \hfill%
    \begin{minipage}[t]{0.485\linewidth}
        \vspace{0pt}
        \centering
        \fontsize{8}{9.5}\selectfont
        \setlength{\tabcolsep}{2pt}
        \renewcommand{\arraystretch}{1.12}
        \begin{tabular*}{\linewidth}{@{\extracolsep{\fill}}lrr@{}}
            \toprule
            \bfseries Removed & \bfseries Success (\%) & \bfseries $\Delta$ (pp) \\
            \midrule
            None (reference) & 15.0 & Ref. \\
            Depth & 10.0 & $-5.0$ \\
            Depth + calibration & 2.5 & $-12.5$ \\
            Segmentation (SAM) & 7.5 & $-7.5$ \\
            Reusable skill library & 10.0 & $-5.0$ \\
            Segmentation + skill library & 7.5 & $-7.5$ \\
            Geometry + SAM + skills & 5.0 & $-10.0$ \\
            \bottomrule
        \end{tabular*}
    \end{minipage}
\end{table}

\smallskip \noindent \textbf{RGB-D grounding.}
The RGB-D grounding plugin maps policy-selected image pixels in the \texttt{main} or \texttt{wrist} view to metric 3D surface coordinates in the robot-base frame using aligned depth and camera calibration.
Following a two-step verify-then-confirm workflow, selecting a pixel first returns an annotated image and an enlarged local crop for visual verification; upon explicit confirmation, the plugin back-projects the depth measurement bound to that specific observation, preventing confirmation against stale or updated views.

\smallskip \noindent \textbf{RGB triangulation.}
Building on calibrated multiview localization in \texttt{uni-robot-agent}~\cite{unirobotagent}, the depth-free triangulation plugin estimates 3D surface points from cross-view correspondences between the \texttt{main} and \texttt{wrist} cameras.
We structure correspondence selection as a two-stage epipolar-guided interaction: selecting a point in the \texttt{main} view projects an epipolar search band onto the \texttt{wrist} view (accompanied by annotated local crops, with out-of-band picks rejected prior to triangulation).
Candidate 3D points are accepted only if they pass parallax, positive-depth, and reprojection-consistency checks, while failed queries return bounded corrective or viewpoint-adjustment hints.

Attaching either plugin zero-shot to a fixed \modelname{}-27B checkpoint on RoboDojo without retraining substantially boosts task success from 11.7\% on raw RGB to 19.2\% with RGB triangulation and 31.7\% with RGB-D grounding (Section~\ref{sec:experiments}, Table~\ref{tab:harness-ablation}), confirming that targeted geometric localization plugins serve as effective plug-and-play enhancers.

\section{Implementation Details}
\label{sec:implementation}
\subsection{Training framework}

We build on slime~\cite{slime}, adapting its rollout and training interfaces to support multimodal robot trajectories and progress-supervised policy optimization.
A Ray-based resource manager integrates simulation environments into the distributed pipeline by allocating environment slots across inference nodes and coordinating their lifecycles.
Each rollout executes in an independent worker process pairing an isolated agent session with a dedicated simulator subprocess, preventing CPU-intensive multimodal processing from blocking a shared event loop or stalling concurrent rollouts.
Each environment further separates its policy-facing MCP frontend (exposing observations and control primitives) from an internal evaluation backend (computing task progress and training feedback), cleanly decoupling agent interaction from reward computation.
To balance inference workloads while preserving node locality and session affinity, a load-aware router combines session-based consistent hashing with active in-flight request counts—tracking only active model-generation requests and excluding episodes awaiting tool execution.
Rollout generation and policy optimization alternate synchronously on 32 NVIDIA H20 GPUs.

\subsection{Task Progress Computation}
\label{sec:task-progress-details}

Following Section~\ref{sec:training_recipe}, the evaluation backend computes verifiable task progress $p_s = \sum_{v \in \mathcal{V}} w_v c_{v,s} \in [0, 1]$ from privileged simulator states (hidden from the policy) and sets $p_s = 1$ upon verified task completion.
On single-object pick-and-place branches, the four stages—approaching, grasping, lifting, and placing—carry weights of $0.2$, $0.2$, $0.2$, and $0.4$; for curriculum subtasks (e.g., picking or placement only), weights over the active subgraph are renormalized to sum to 1.
Each stage credit $c_{v,s} \in [0, 1]$ is computed as follows:

\smallskip \noindent \emph{(1) Approaching.}
We measure the distance from the gripper reference point to an object-specific grasp region—for bowls, a circular ring along the wall positioned half a bowl height below the fitted rim (zero default tolerance, with a fallback scale of six times the fitted radius if initially within tolerance).
This distance is normalized into a proximity score relative to the geometric tolerance and initial separation, and combined with wrist-camera target visibility and orientation alignment ($15^\circ$ tolerance, where applicable) in a normalized $3:1:1$ ratio.
Completion requires reaching the target region with valid visibility and orientation, encouraging visually grounded pre-grasp alignment.

\smallskip \noindent \emph{(2) Grasping.}
Grasp establishment is evaluated continuously through simulator contact checks, assigning a binary credit for valid contact.
Requiring physical contact predicates encourages grounded grasp acquisition rather than closing the gripper near the object.

\smallskip \noindent \emph{(3) Lifting.}
We measure the object's vertical displacement relative to its initial reference height.
A valid lift requires maintaining an active grasp, raising the object beyond $h_{\mathrm{lift}} = 0.05\,\mathrm{m}$ (or a task-specific threshold), and breaking supporting contact with non-robot geometry to distinguish true lifting from pushing.
Completion grants a retained binary milestone credit throughout subsequent transport and placement so that lowering the object does not erase prior progress.

\smallskip \noindent \emph{(4) Placing.}
We combine geometric alignment to the destination with task-specific contact conditions—for bowl-on-plate placement, measuring horizontal and vertical offsets with horizontal tolerance $\epsilon_{xy} = 0.03\,\mathrm{m}$ and shaping scale $\ell_{\mathrm{place}} = 0.15\,\mathrm{m}$—and map this offset to a smooth proximity score that doubles upon physical contact with the destination.
Once the grasped object leaves its initial support, credit is measured as net gain over the initial layout so favorable starting configurations yield no unearned progress.
Placement predicates are evaluated continuously: an inaccurate or crooked placement lowers the proximity score, and releasing while misaligned forfeits grasping credit without earning placement completion, causing a net progress drop that discourages off-center release.

\subsection{Reinforcement Learning Configurations}

We initialize the main policy from Qwen3.8-27B and collect multi-turn interactions through the Codex-based harness (Appendix~\ref{app:harness}) using RGB observations, proprioceptive feedback, and interaction history, while keeping reward-evaluation simulator states hidden.
Table~\ref{tab:rl-implementation} summarizes all rollout, decoding, optimization, reward, and curriculum hyperparameters, and Table~\ref{tab:stage-implementation} lists the stage-specific schedule across Stages~1--3.
The 27B policy is trained with tensor, pipeline, and context parallelism of 4, 2, and 1 (four data-parallel replicas), sequence parallelism, and full-layer activation recomputation; given 512 trajectories per rollout batch and a global batch size of 128, each rollout batch performs four asymmetric PPO-clipped updates with truncated importance weighting and no KL or entropy regularization.
Loss supervision covers only policy-generated reasoning and tool-call tokens (masking prompts, observations, tool responses, and compaction outputs), averaged per trajectory and weighted equally across trajectories.
From Stage~2 onward (including RL continuation), context compaction is disabled and rollouts terminate early after 20 consecutive turns without a strict new maximum in task progress, receiving zero success reward while retaining progress.

Our RL training uses only the scenes and tasks from LIBERO-Spatial: we decompose the curriculum into two subtasks—bowl grasping-and-lifting and placement—together with the full task, and use rule-based generation to synthesize 500 initial states disjoint from the test set for each subtask and the full task (1,500 training instances in total), verifying every state via inverse kinematics (IK).
During training, instances are sampled uniformly across eligible curriculum nodes; each distinct sample qualifies once its group success rate strictly exceeds $\tau$ ($\ge 3/8$ successes), unlocking a parent when all immediate children reach $c_{\mathrm{unlock}}$ qualified samples while keeping non-root children active until $c_{\mathrm{complete}}$ and sampling unlocked roots with replacement.

\begin{table}[t]
    \centering
    \caption{Reinforcement learning rollout, decoding, optimization, reward, and curriculum configurations for the 27B policy.}
    \label{tab:rl-implementation}
    \label{tab:rollout-implementation}
    \setlength{\tabcolsep}{4pt}
    \renewcommand{\arraystretch}{1.12}
    \fontsize{8}{9.5}\selectfont
    \def\paramgroup#1{\rowcolor{tableGroup}\multicolumn{2}{@{}l@{}}{\rule{0pt}{2.2ex}\bfseries #1}\\}
    \begin{minipage}[t]{0.48\linewidth}
        \begin{tabular*}{\linewidth}{@{\extracolsep{\fill}}ll@{}}
            \toprule
            \bfseries Parameter & \bfseries Value \\
            \midrule
            \paramgroup{Rollout \& Decoding}
            Inference engines & 8 (SGLang) \\
            Tensor parallelism per engine & 4 \\
            Concurrent requests per engine & 32 \\
            Maximum concurrent environments & 256 \\
            Task groups per rollout batch & 64 \\
            Trajectories per group $K$ & 8 \\
            Trajectories per rollout batch & 512 \\
            Maximum response length & 16,384 tokens \\
            Reasoning-token budget & 8,192 tokens \\
            Reasoning effort & \texttt{medium} \\
            Sampling temperature & 1.0 \\
            Top-$p$ & 1.0 \\
            Top-$k$ filtering & Disabled \\
            \paramgroup{Curriculum}
            Qualification threshold $\tau$ & 0.25 \\
            Unlock count $c_{\mathrm{unlock}}$ & 2 \\
            Retirement count $c_{\mathrm{complete}}$ & 5 \\
            \bottomrule
        \end{tabular*}
    \end{minipage}%
    \hfill%
    \begin{minipage}[t]{0.48\linewidth}
        \begin{tabular*}{\linewidth}{@{\extracolsep{\fill}}ll@{}}
            \toprule
            \bfseries Parameter & \bfseries Value \\
            \midrule
            \paramgroup{Policy Optimization}
            Global optimization batch size & 128 \\
            Epochs per collected batch & 1 \\
            Optimizer & Adam \\
            Learning rate & $10^{-6}$ \\
            Learning-rate schedule & Constant \\
            Adam $(\beta_1,\beta_2)$ & $(0.9,0.98)$ \\
            Weight decay / dropout & 0 / 0 \\
            Lower clipping $\varepsilon_{\mathrm{low}}$ & 0.2 \\
            Upper clipping $\varepsilon_{\mathrm{high}}$ & 0.28 \\
            Importance-weight upper bound & 2 \\
            KL and entropy coefficients & 0 \\
            \paramgroup{Rewards \& Advantages}
            Success / failure reward & 1 / 0 \\
            Progress coefficient $\alpha_p$ & 0.5 \\
            Efficiency coefficient $\alpha_e$ & 0.05 \\
            Efficiency reference budget $b$ & 64 turns \\
            Turn-return std.\ floor $\sigma_{\min}$ & 0.01 \\
            \bottomrule
        \end{tabular*}
    \end{minipage}
\end{table}

\begin{table}[t]
    \centering
    \caption{Stage-specific training configuration.
    All stages use the same context window, while context compaction is enabled only in Stage 1.}
    \label{tab:stage-implementation}
    \setlength{\tabcolsep}{4pt}
    \renewcommand{\arraystretch}{1.12}
    \fontsize{8}{9.5}\selectfont
    \begin{tabular*}{\linewidth}{@{\extracolsep{\fill}}lccc@{}}
        \toprule
        \bfseries Parameter & \bfseries Stage 1 & \bfseries Stage 2 & \bfseries Stage 3 \\
        \midrule
        Context window (tokens) & 65,536 & 65,536 & 65,536 \\
        Compaction threshold (tokens) & 57,344 & -- & -- \\
        Maximum compactions per episode & 2 & 0 & 0 \\
        Turn-level advantage weight $\lambda$ & 1 & 1 & 0 \\
        Trajectory progress source & Final & Final & Peak \\
        Progress-stagnation limit (turns) & Disabled & 20 & 20 \\
        Training steps & 30 & 20 & 82 \\
        \bottomrule
    \end{tabular*}
\end{table}

\subsection{Distillation Configurations}

Following the trajectory curation pipeline in Section~\ref{sec:training_recipe}, we distill Qwen3.5-4B on $\mathcal{D}_{\mathrm{distill}}$ via supervised next-token prediction restricted to assistant outputs (masking system prompts, user messages, images, and tool responses under the chat template).
Training uses BF16 precision, FlashAttention, full-layer activation recomputation, and a distributed optimizer, with hyperparameters listed in Table~\ref{tab:distillation-implementation}.
The distilled checkpoint then undergoes on-policy RL continuation on the 500 full-task LIBERO-Spatial instances for 30 updates under Stage~III supervision using the same RL pipeline.

\begin{table}[t]
    \centering
    \caption{Supervised distillation configuration.}
    \label{tab:distillation-implementation}
    \setlength{\tabcolsep}{4pt}
    \renewcommand{\arraystretch}{1.12}
    \fontsize{8}{9.5}\selectfont
    \begin{minipage}[t]{0.48\linewidth}
        \begin{tabular*}{\linewidth}{@{\extracolsep{\fill}}ll@{}}
            \toprule
            \bfseries Parameter & \bfseries Value \\
            \midrule
            Retained trajectories & $\approx$18k \\
            Optimizer & Adam \\
            Learning rate & $2 \times 10^{-6}$ \\
            Learning-rate schedule & Constant \\
            \bottomrule
        \end{tabular*}
    \end{minipage}%
    \hfill%
    \begin{minipage}[t]{0.48\linewidth}
        \begin{tabular*}{\linewidth}{@{\extracolsep{\fill}}ll@{}}
            \toprule
            \bfseries Parameter & \bfseries Value \\
            \midrule
            Global batch size & 64 \\
            Microbatch size & 1 \\
            Training epochs & 2 \\
            Weight decay & 0 \\
            \bottomrule
        \end{tabular*}
    \end{minipage}
\end{table}

\subsection{Evaluation and Inference Settings}

We evaluate Neso on simulators using task instructions, RGB observations, and robot states through a shared agent harness.
Each episode starts from a predefined task-specific scene configuration, with a budget of 200 robot actions for LIBERO and 250 for RoboDojo.
We use a sampling temperature of 1.0, top-p of 0.95, and top-k of 20.
Each model response is limited to 16,384 tokens, including a reasoning budget of 8,192 tokens.
The context window is set to 65,536 tokens, with automatic compaction triggered at 57,344 tokens.

\section{Details of the LIBERO-Enhance Benchmark}
\label{app:libero-enhance}

\begin{figure*}[t]
    \centering
    \includegraphics[width=\textwidth]{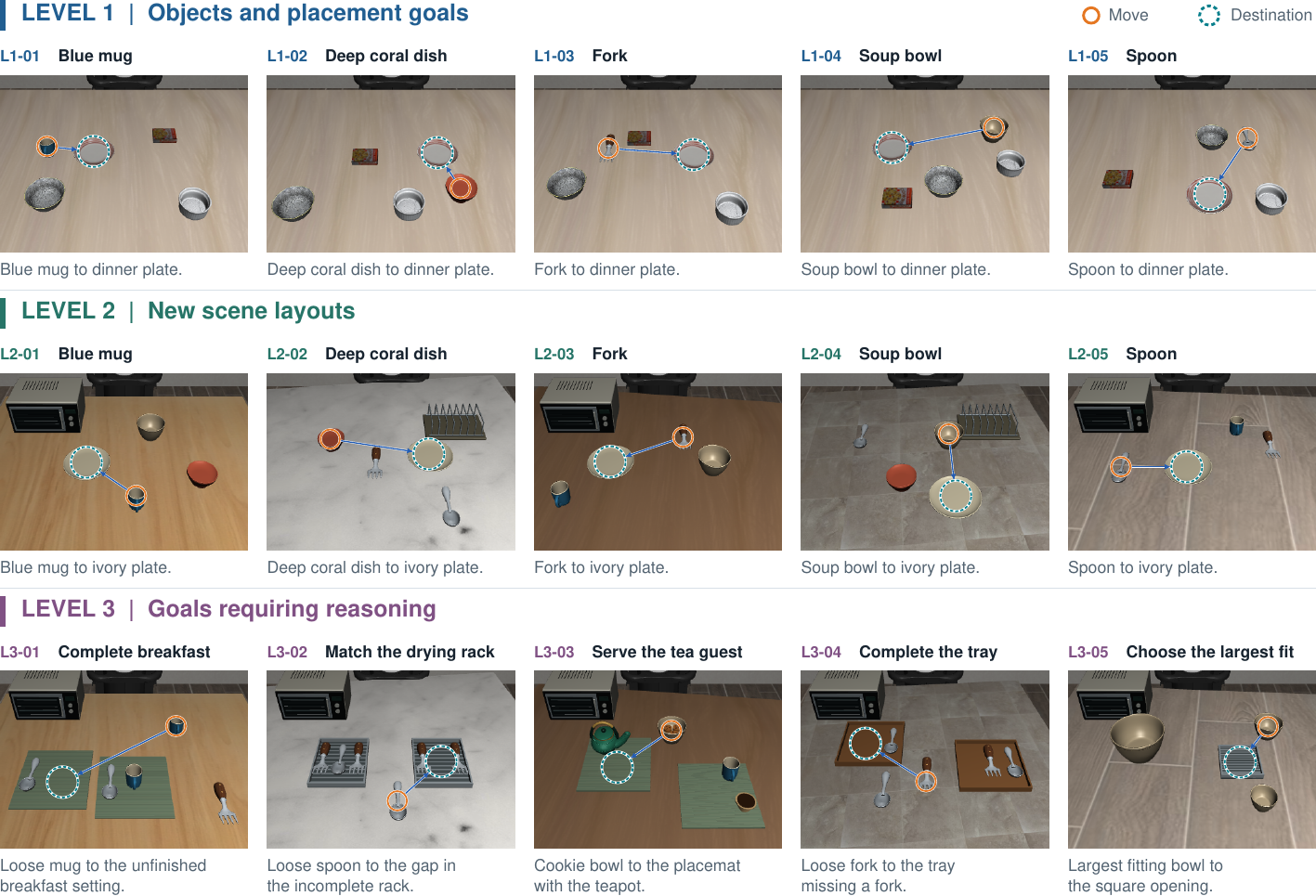}
    \caption{\textbf{Overview of LIBERO-Enhance tasks.}
    Each panel shows the first of five fixed initial states per task (15 tasks, 75 episodes total).
    Orange circles mark target manipulation objects, dashed teal circles mark destination supports, and arrows indicate intended transfers (explanatory overlays only, withheld from the policy).
    Levels~1 and~2 pair the same five objects across existing LIBERO scenes (dinner-plate goals) and rearranged layouts (ivory serving-plate goals); Level~3 requires resolving relational or geometric constraints from the scene, evaluated via the designated object--support placement predicate.}
    \label{fig:libero-enhance-tasks}
\end{figure*}

\smallskip \noindent \textbf{Evaluation objective.}
LIBERO-Enhance evaluates tabletop pick-and-place generalization beyond familiar training distributions across three difficulty tiers (Figure~\ref{fig:libero-enhance-tasks}): Level~1 introduces unseen target objects and placement goals in existing LIBERO scenes, Level~2 alters scene layouts while preserving the same objects, and Level~3 requires inferring the target object, destination, or both from language and visual scene context.

\begin{itemize}[leftmargin=1.5em,itemsep=2pt,topsep=3pt]
    \item \emph{Level~1 (Unseen objects and goals):} Five tasks placed in existing LIBERO tabletop scenes using a blue mug, deep coral dish, fork, soup bowl, and spoon; instructions explicitly name the target object and an existing dinner plate as the destination.
    \item \emph{Level~2 (New scene layouts):} Five object-paired tasks using the same objects in rearranged tabletops with an ivory serving plate and additional clutter, isolating robustness to layout and target-plate shifts under matched grasp-and-place skills.
    \item \emph{Level~3 (Scene-grounded reasoning):} Five tasks whose goals depend on visual relationships or geometric constraints—completing an unfinished breakfast setting, matching symmetry across a drying rack, serving cookies to the guest who ordered tea, mirroring a reference tray, and selecting the largest bowl that fits entirely inside a square opening.
\end{itemize}

\smallskip \noindent \textbf{Dataset construction and validation.}
The benchmark comprises 15 tasks with five fixed initial states per task (75 episodes total, 25 per level), each pairing an English instruction with scene assets and a simulator goal.
We adjust the dimensions and collision geometry of the forks, spoons, bowls, and deep coral dish to match the simulated gripper, and widen selected tray and rack clearances accordingly.
Candidate layouts are generated under fixed random seeds by independently repositioning loose objects and supports (placemats, trays, racks) subject to tabletop-boundary and clearance checks, while moving supported items together with their supports to preserve relational cues; settled states are saved and shared across all evaluations.
Each saved state is validated by restoring the simulator, confirming the goal is initially unsatisfied, and replaying a single-grasp-and-place reference sequence—all 75 states pass.
At test time, the policy receives state, instruction and RGB observations (reference actions and goal renderings are used solely for validation and illustration).

\smallskip \noindent \textbf{Success criteria.}
In Levels~1 and~2, success requires the target object to remain stably placed on the designated plate for five consecutive steps.
In Level~3, success is recorded on the first step satisfying the designated object--support placement predicate: for the breakfast, tea, and tray tasks, physical contact with the object reference point at or above the support reference point and horizontal distance $<6\,\mathrm{cm}$; for the drying-rack and bowl tasks, the standard LIBERO placement predicate with a $3\,\mathrm{cm}$ horizontal threshold.
Note that Level~3 evaluation scores this object--support placement relationship without separately enforcing full-arrangement matching, upright orientation, or whole-rim containment.

\section{More Representative Results}
\begin{figure}[htbp]
  \centering
  \includegraphics[width=\linewidth]{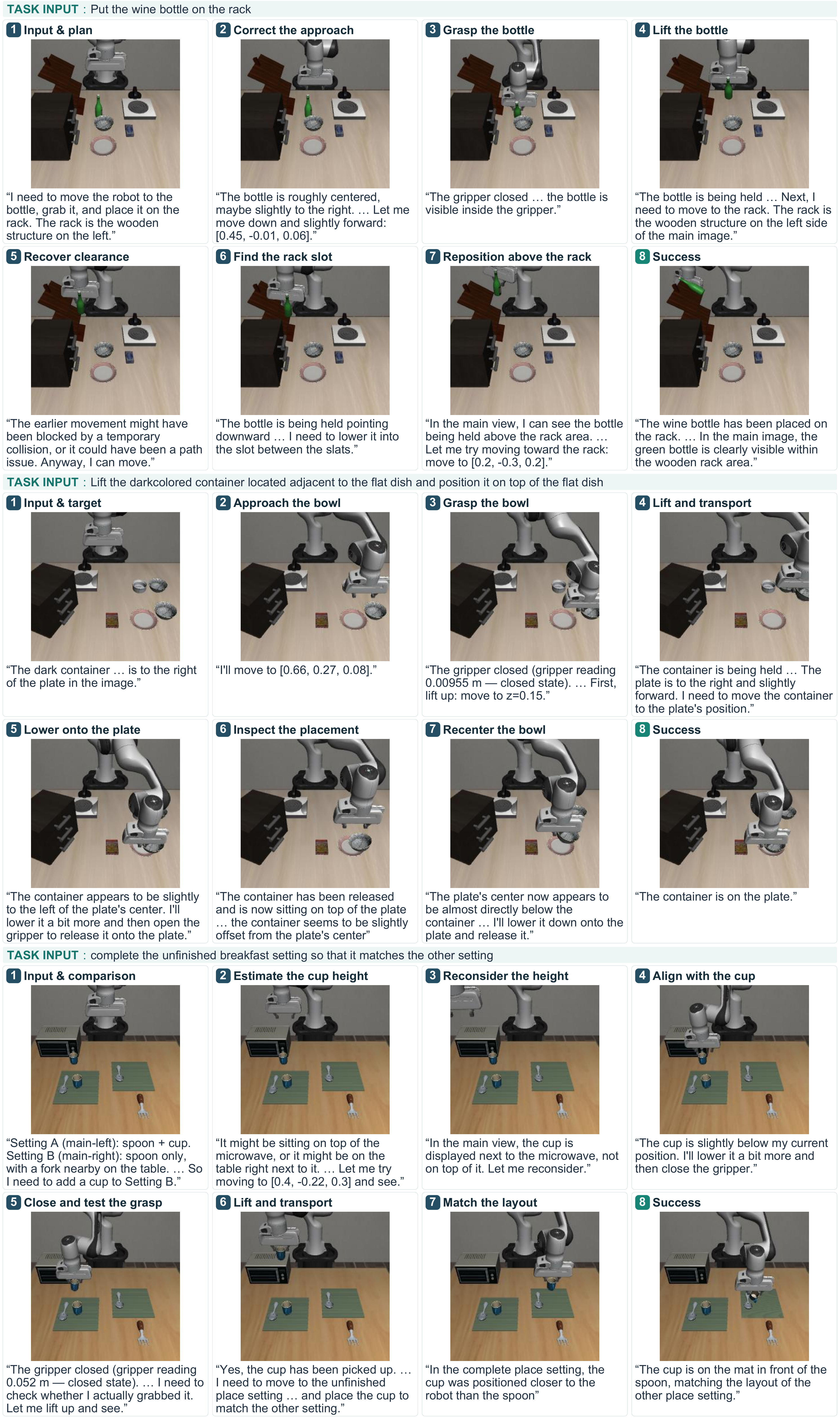}
  \caption{\modelname{}-27B trajectories, each one on LIBERO-PRO Goal, Plus, and Enhance.}
  \label{fig:libero_kitchen_3tasks_long}
\end{figure}

\begin{figure}[htbp]
  \centering
  \includegraphics[width=\linewidth]{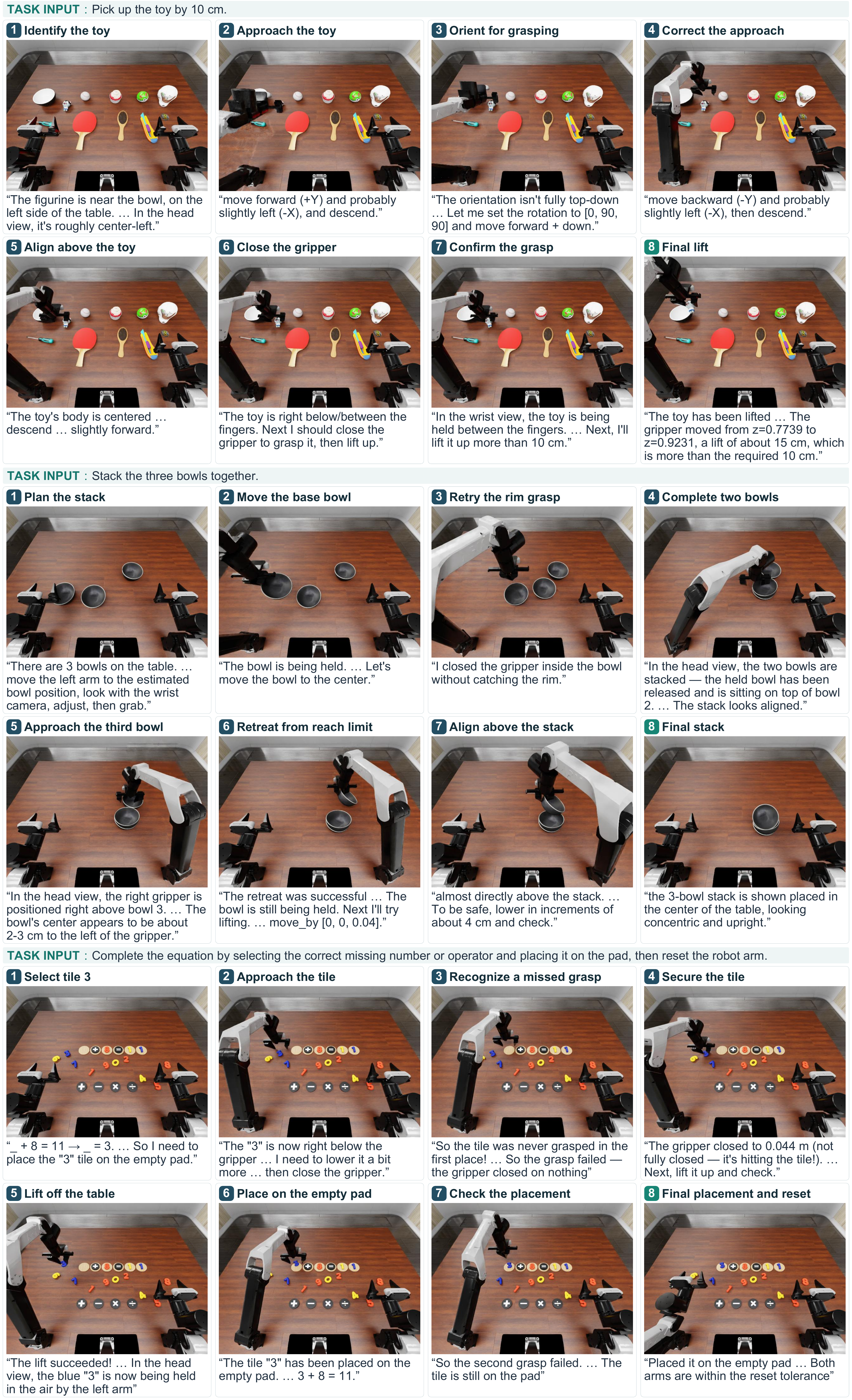}
  \caption{Complete manipulation trajectories from \modelname{}-27B on General Pick-up, Stack Bowls, and Solve Equation tasks in RoboDojo.}
  \label{fig:dojo_raw_3tasks_long}
\end{figure}

\begin{figure}[htbp]
  \centering
  \includegraphics[width=\linewidth]{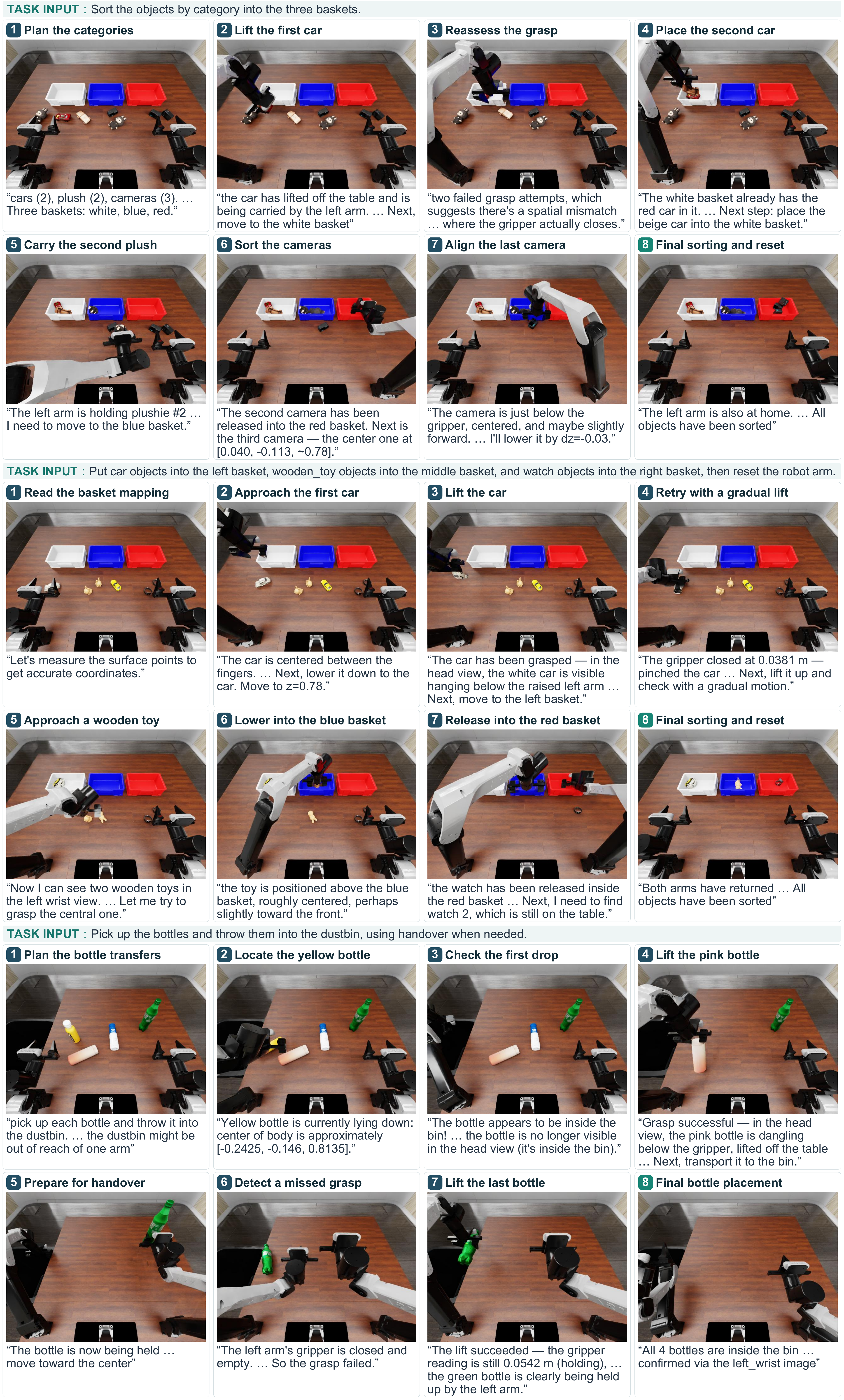}
  \caption{Complete manipulation trajectories from \modelname{}-27B w/ depth plugin on Classify Objects, Classify by Language, and Put Bottles in Dustbin tasks in RoboDojo.}
  \label{fig:dojo_depth_3tasks_long}
\end{figure}

\begin{figure}[htbp]
  \centering
  \includegraphics[width=\linewidth]{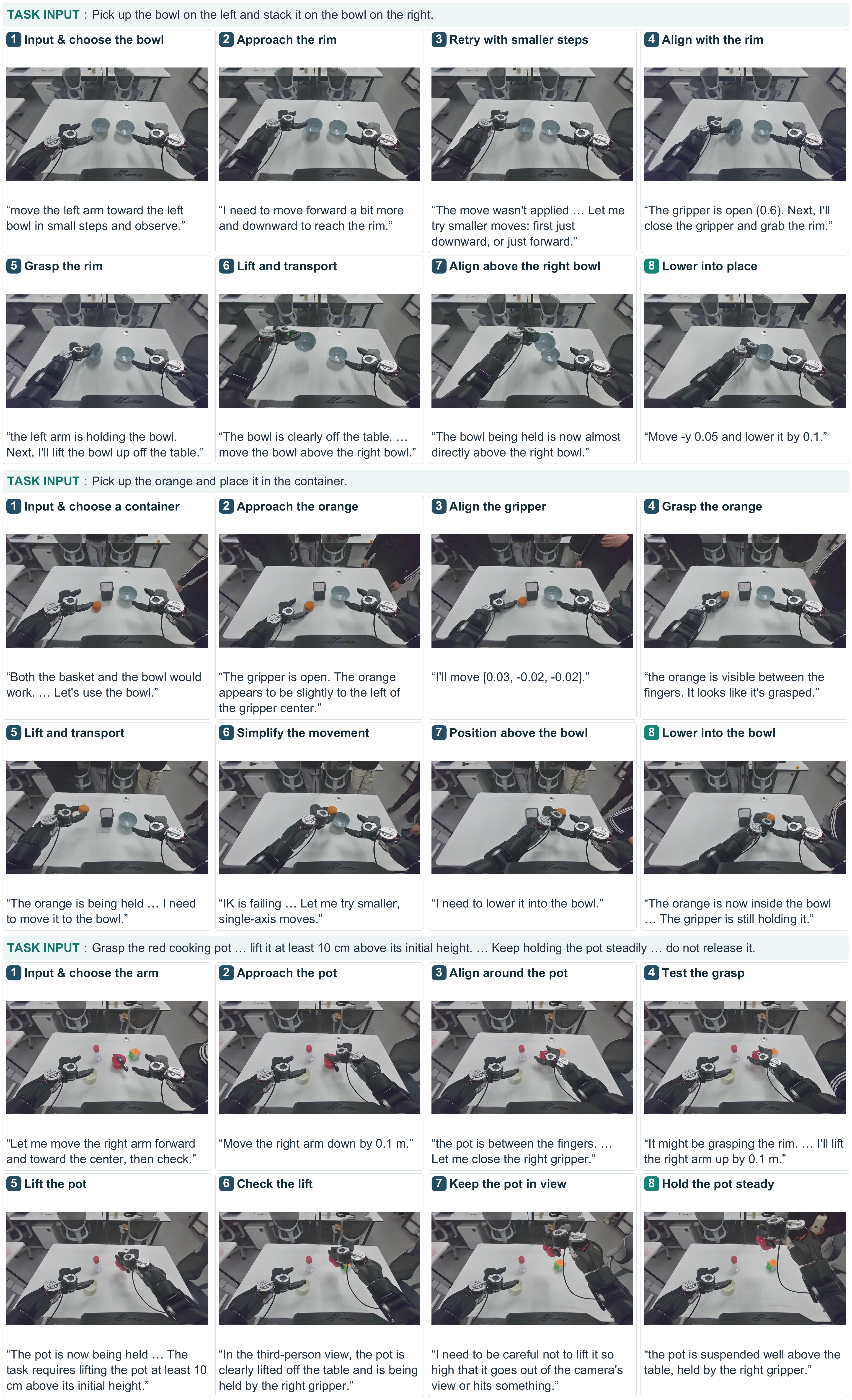}
  \caption{Complete manipulation trajectories from \modelname{}-27B on Bowl Stacking, Orange Placement into a Container, and Red Pot Lifting in real world.}
  \label{fig:openarm_3tasks_long}
\end{figure}

We present four additional figures illustrating representative successful trajectories. The first includes placing a wine bottle on a rack in LIBERO-PRO, placing a bowl on a plate in LIBERO-Plus, and completing a breakfast setting in Kitchen75, as shown in Figure~\ref{fig:libero_kitchen_3tasks_long}. The second covers general pick-up, stack bowls, and slove equation in RoboDojo, as shown in Figure~\ref{fig:dojo_raw_3tasks_long}. The third shows put bottles in dustbin, classify by language, and classify objects in RoboDojo, as shown in Figure~\ref{fig:dojo_depth_3tasks_long}.
The fourth presents real-world trajectories for bowl stacking, orange placement into a container, and red pot lifting, as shown in Figure~\ref{fig:openarm_3tasks_long}.
Each trajectory is illustrated with keyframes from the initial observation to task completion, paired with selected excerpts of the model’s reasoning.

\suppressfloats[htbp]

\suppressfloats[htbp]

\suppressfloats[htbp]

\suppressfloats[htbp]
\end{document}